\documentclass[10pt]{article}
\usepackage[numbers,sort&compress]{natbib}
\usepackage{paidex-report}
\usepackage{wrapfig}

\newcommand{\PaidexTableSpacing}{%
  \renewcommand{\arraystretch}{1.2}%
  \setlength{\aboverulesep}{1.6pt}%
  \setlength{\belowrulesep}{2pt}%
}

\reportname{Paidex}
\title{Dense Interaction Caption is All You Need} 
\author{Primotion Team}
\authorname{Shiyi Liang}
\authorname{Xinpan Meng}
\authorname{Tong Lin}
\authorname{Haisen He}
\authorname{Yifan Bai}
\authorname{Zihao Liu}
\authorname{Siyi Lang}
\authorname{Yiming Mao}
\authorname{Zhijie Kang}
\authorname{Chi Zhang}
\authorname{Chunsen Huang}
\authorname{Hanqi Zhang}
\authorname{Gangcheng Zhang}
\authorname{Xinyuan Chang}
\authorname{Zhiheng Ma}
\date{}

\begin{document}

\maketitle

\begin{abstract}
\textbf{What limits the scalability of dexterous manipulation pretraining from egocentric human \mbox{demonstrations?}} A single task description can span many hand movements, allowing a policy to predict actions from visual cues alone. More videos may reinforce these shortcuts and limit generalization. We introduce Paidex, a vision-language-action model pretrained on approximately 200,000 hours of egocentric human demonstrations. We align hand trajectories with automatically generated \emph{Dense Interaction Captions} describing the scene and each hand's actions and targets. These captions distinguish actions within a scene and link similar skills across scenes. To help preserve the backbone's vision-language capabilities, we extend next-token prediction to discrete actions and jointly train a continuous action expert via flow matching. Our progress model, Yuheng, guides reinforcement learning by scoring how much each action segment advances the task. Paidex achieves 50.3\% success on HandsOn Core-50 versus 43.0\% for TouchWAM. On DexJoCo-X Training v1, Paidex averages 70.67\% success across seven hands versus 41.62\% for Being-H0.5 with FAAS. On Bench2Dex, Paidex earns a composite score of 72.32 and achieves 61.62\% success in the \emph{Full} setting, comparable to the 61.54\% reported for GPT-6 Astra with in-context learning and a $10\times$ execution budget. Across six real-world tasks, Paidex averages 28.3\% success with 10 demonstrations per task, compared with 10.0\% for $\pi_{0.5}$ with 50. After fine-tuning on 50 demonstrations per task and reinforcement learning on autonomous and expert-corrected rollouts, Paidex reaches 66.7\%, 56.7 percentage points above the same $\pi_{0.5}$ baseline.

\par\smallskip
{\centering\sffamily\bfseries
  \href{https://primotion-ai.github.io/Paidex/}{\raisebox{-2pt}{\includegraphics[page=1,height=11.5pt]{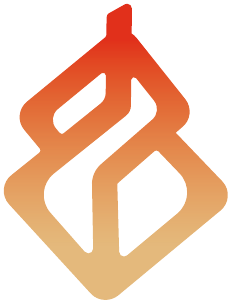}}\hspace{0.38em}\textcolor{BrandRed}{Project}}\qquad
\href{https://github.com/primotion-ai/Paidex}{\raisebox{-2pt}{\includegraphics[page=2,height=11.5pt]{abstract-icons.pdf}}\hspace{0.38em}\textcolor{BrandRed}{Code}}\qquad
\href{https://huggingface.co/lsy2021/Paidex}{\raisebox{-2pt}{\includegraphics[page=3,height=11.5pt]{abstract-icons.pdf}}\hspace{0.38em}\textcolor{BrandRed}{Hugging Face}}\par}
\end{abstract}

\section{Introduction}
Large-scale pretraining for dexterous manipulation aims to teach robots skills that generalize across scenes and instructions~\cite{rtx,octo,openvla,pi05}. Egocentric videos show how people perform the same task in different environments and pursue different goals in the same scene~\cite{egodex,egoverse,egoscale}. \emph{But what limits the scalability of dexterous manipulation pretraining from egocentric human demonstrations?} A single task description can cover many distinct actions~\cite{demian,egosteer}. For example, \emph{clear the table} applies whether a demonstrator first reaches for a cup or a bowl. If people usually pick up the nearer object first, a policy can exploit a \emph{visual shortcut} and predict the next reach from proximity alone~\cite{shortcut,liberocf,langgap}. More demonstrations can reinforce this association without teaching the robot to reach for the farther object when asked. Prediction error may then fall as the dataset grows, while the gains in generalization remain small.

\begin{figure}[!t]
  \centering
  \includegraphics[width=\linewidth]{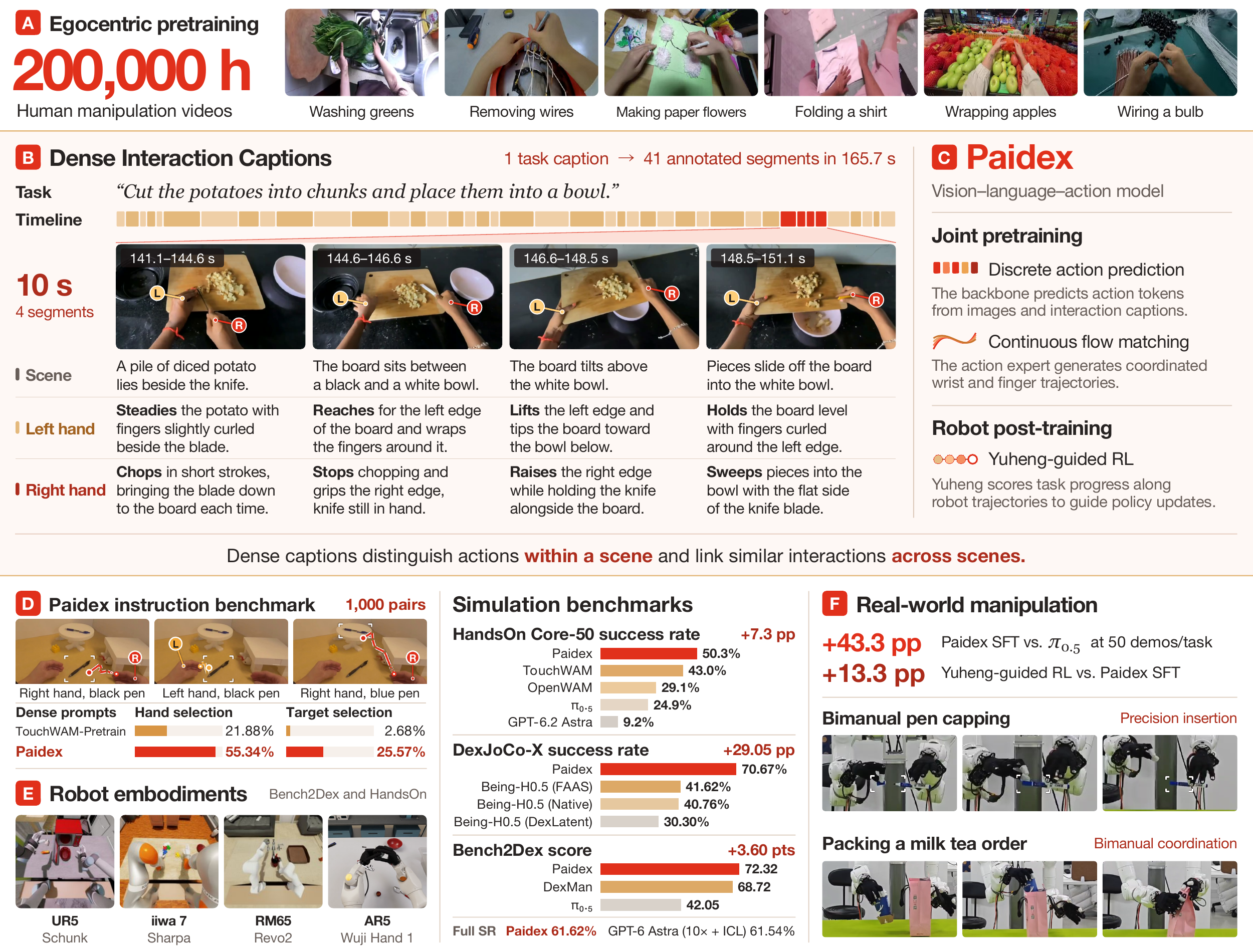}
  \caption{\textbf{Overview of Paidex.}
  \textbf{(A)} We pretrain Paidex on 200,000 hours of egocentric human demonstrations.
  \textbf{(B)} One EgoStand~\cite{egostand} task description spans 41 segments in 165.7 seconds. During the highlighted 10 seconds, the left hand steadies the potato and then lifts the board, while the right hand cuts the potato and sweeps the pieces into the bowl.
  \textbf{(C)} We jointly train discrete action prediction and continuous flow matching, then use Yuheng's progress scores to guide reinforcement learning.
  \textbf{(D)} Our Paidex instruction benchmark uses 500 hand-selection and 500 target-selection pairs from EgoDex~\cite{egodex}. Curves trace mean index fingertip paths over four matched seeds. Bars show paired pass rates with dense prompts (Table~\ref{tab:paidex-instruction-models}).
  \textbf{(E)} We show four arm--hand combinations, success rates on HandsOn~\cite{handson} and DexJoCo-X Training v1~\cite{dexjoco,dexjocov1}, and Bench2Dex scores~\cite{bench2dex}.
  \textbf{(F)} The frames show pen capping and milk tea packing. The gains refer to mean success across all six real-world tasks.}
  \label{fig:paidex-overview}
\end{figure}

We introduce Paidex (Figure~\ref{fig:paidex-overview}), a vision-language-action model pretrained on approximately 200,000 hours of egocentric human demonstrations. After filtering unreliable tracks and standardizing hand coordinates, we segment each video at changes in action, target, or contact. Our \emph{Dense Interaction Captions} describe the initial scene and each hand's motion, contacts, and target. We pair each action chunk with the caption active at its start. Within a scene, these captions distinguish actions that share a task description. Across scenes, they link instances of the same skill even when object placement calls for different movements. To preserve the backbone's vision-language capabilities, we extend its next-token objective to discrete wrist and finger actions~\cite{rt2,ki,xtok}. We jointly train a continuous action expert via flow matching~\cite{flow,pi0} to predict hand trajectories and head motion to account for changes in viewpoint. After robot fine-tuning, we face a related ambiguity. A successful rollout can include both a missed grasp and the correction that enabled recovery. During reinforcement learning, our general-purpose progress model Yuheng~\cite{yuheng} scores local progress so we can select and weight the segments that advance the task.

A low best-of-$K$ trajectory error can mask a visual shortcut. One sample may match a demonstration even if the policy rarely chooses that action on command. We therefore introduce a \emph{paired instruction-following evaluation}. We hold the image, hand state, and sampling noise fixed, change only the requested hand or target, and require both predictions to be correct. On EgoDex~\cite{egodex}, paired pass rates improve as we scale the data from 20,000 to 200,000 hours or increase model capacity, even as trajectory error levels off. With the same amount of training data, dense captions outperform task-level captions on both tests. We also identify a \emph{linguistic shortcut}. When the left hand is always described first, sentence position can reveal which hand should act. Randomizing the order during training reduces this sensitivity. We next evaluate complete tasks in simulation and on real robots. Paidex achieves 50.3\% success on HandsOn Core-50~\cite{handson}, 7.3 percentage points above TouchWAM~\cite{touchwam}. On DexJoCo-X Training v1~\cite{dexjoco,dexjocov1}, a single Paidex policy averages 70.67\% success across seven hands, 29.05 percentage points above Being-H0.5 with FAAS~\cite{being}. On Bench2Dex~\cite{bench2dex}, Paidex achieves 61.77\% mean success and a composite score of 72.32, 3.60 points above DexMan~\cite{dexman,benchboard}. On all six real-world tasks, Paidex outperforms $\pi_{0.5}$~\cite{pi05} with one fifth as many demonstrations (10 versus 50 per task, Table~\ref{tab:paidex-demo-efficiency}). With 50 demonstrations per task, supervised fine-tuning (SFT) yields 53.3\% mean success for Paidex and 10.0\% for $\pi_{0.5}$, a gap of 43.3 percentage points. Yuheng-guided reinforcement learning with autonomous rollouts and expert corrections raises mean success to 66.7\%, improving on Paidex SFT by 13.3 percentage points overall and by 10 to 20 points on each task (Table~\ref{tab:paidex-real}).

\clearpage\section{Paidex}

\subsection{Model}
\begingroup
\setlength{\parskip}{2.5pt plus 1pt minus 1pt}
\setlength{\intextsep}{5pt plus 1pt minus 1pt}
\captionsetup[figure]{skip=4pt}
Paidex couples a vision--language backbone with a continuous action expert (Figure~\ref{fig:paidex-model}). Given a single egocentric image, a language prompt, and the current state of both hands, the policy predicts coordinated wrist, finger, and head motion. In egocentric video, a stationary hand can move across the image as the demonstrator turns their head. To account for these viewpoint changes, the action expert jointly predicts hand motion and the translation and rotation of the head relative to its initial pose. We express hand trajectories in the camera frame fixed at the observation time so that subsequent camera motion does not alter the hand targets. We predict each wrist pose relative to its initial pose so that the same reach can start from different positions. Absolute finger joint angles specify the desired grasp directly.

\begin{figure}[!ht]
  \centering
  \includegraphics[width=.92\linewidth]{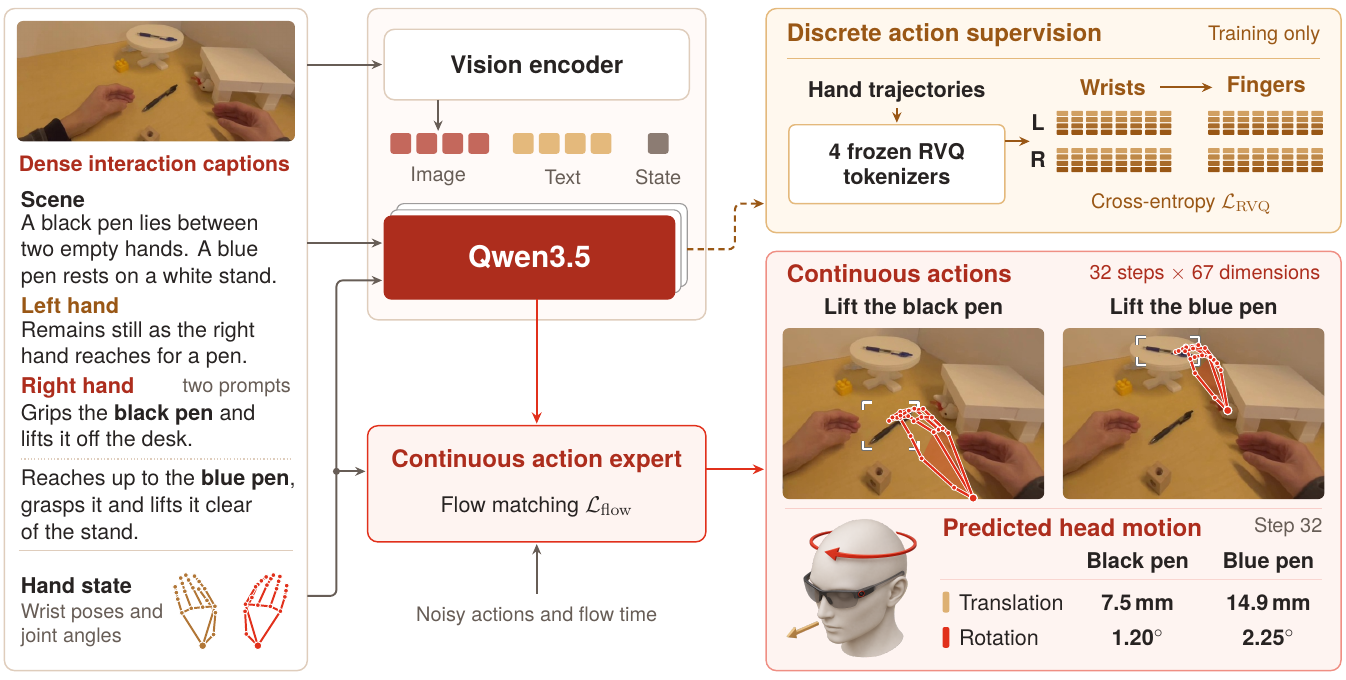}
  \caption{\textbf{Paidex architecture.} Four frozen tokenizers provide discrete targets via residual vector quantization (RVQ). The action expert predicts continuous motion without decoding these tokens. The two prompts differ in the target pen. We hold the image, hand state, and noise seed fixed. Red skeletons show the predicted right hand at the end of each open-loop trajectory. White corners mark the requested pen. Head translation and rotation are relative to the initial pose.}
  \label{fig:paidex-model}
\end{figure}

We name each Paidex variant after its Qwen3.5 backbone~\cite{qwen35} (Table~\ref{tab:paidex-sizes}). The backbone encodes the image and language prompt alongside a learned embedding of the hand state. A dense interaction caption describes the scene, identifies which hand acts on which object, and specifies how contact changes. These details distinguish actions that are equally plausible from the image alone. \par To help preserve the backbone's vision--language capabilities while adapting it to control, we extend its next-token objective to discrete hand actions~\cite{openvla,fast,ki}. Building on X-Tokenizer~\cite{xtok}, we use four independent action tokenizers based on residual vector quantization~\cite{vqbet}. For each hand, one autoencoder encodes wrist motion and the other encodes finger articulation. The backbone predicts wrist tokens before finger tokens so that the grasp can depend on the planned reach. At each decoding step, it predicts one token per hand in parallel.

The action expert receives a separate projection of the hand state to anchor the trajectory at the current configuration. To incorporate visual and linguistic context throughout motion generation, we match each expert layer to a full-attention layer in the backbone according to their relative depths. Each expert layer projects the corresponding image, language, and state features into its own attention keys and values. We exclude target action tokens from this context so the expert cannot rely on them during training. The expert learns a velocity field through conditional flow matching~\cite{flow}. At inference, we run the backbone once and reuse its features as the expert transforms Gaussian noise into a continuous trajectory.

\par\noindent\begin{minipage}{\linewidth}
  \centering
  \captionsetup{position=top,skip=10pt,hypcap=false}
  \captionof{table}{\textbf{Paidex model configurations.} The language model and action expert have equal depth. Totals include the hand-state projector and exclude the frozen action tokenizers.}
  \label{tab:paidex-sizes}
  \small
  \PaidexTableSpacing
  \setlength{\tabcolsep}{6pt}
  \begin{tabular}{lcccccc}
    \toprule
    \raisebox{-8.6pt}[0pt][0pt]{Model} & \raisebox{-8.6pt}[0pt][0pt]{\# Layers} &
    \multicolumn{2}{c}{VLM} & \multicolumn{2}{c}{Action Expert} &
    \raisebox{-8.6pt}[0pt][0pt]{Total Params} \\
    \cmidrule(lr){3-4}\cmidrule(lr){5-6}
    & & Hidden Size & Params & Hidden Size & Params & \\
    \midrule
    \texttt{Paidex-2B} & 24 & 2048 & 2.28B & 1024 & 512M & 2.80B \\
    \texttt{Paidex-4B} & 32 & 2560 & 4.62B & 1024 & 714M & 5.34B \\
    \texttt{Paidex-9B} & 32 & 4096 & 9.68B & 1024 & 815M & 10.51B \\
    \bottomrule
  \end{tabular}
\end{minipage}\par
\endgroup

\clearpage
\subsection{Pretraining}
\begingroup
\setlength{\parskip}{3pt plus 1pt minus 1pt}\setlength{\intextsep}{4pt}
\begin{figure}[!ht]
  \centering
  \includegraphics[width=\linewidth]{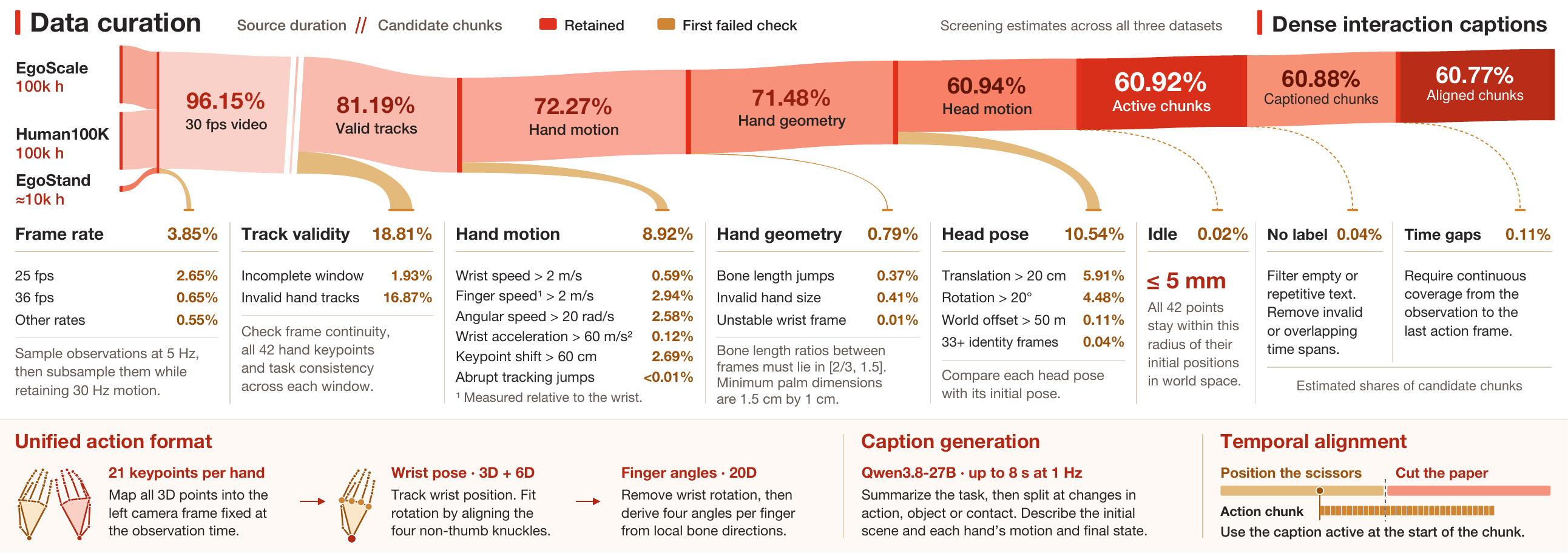}
  \caption{\textbf{Data curation and dense interaction captions.} We measure frame-rate exclusions by duration and all subsequent rates as shares of the original candidate chunks. Gold branches indicate the first failed check. The final two estimates use labeled video time as a proxy for caption coverage across chunks.}
  \label{fig:paidex-pretraining}
\end{figure}

\textbf{Unified data format.} Each training example pairs a single egocentric image, the current state of both hands, and a language prompt with an \emph{action chunk}~\cite{act}. This chunk contains the wrist, finger, and head trajectories over a fixed horizon following the observation.

Head motion changes the apparent path of a reach. We therefore express all 21 keypoints of each hand in the left camera frame fixed at observation time and record subsequent head motion separately. To isolate finger articulation, we estimate wrist rotation by aligning the four non-thumb knuckles relative to the tracked wrist. After removing wrist translation and rotation, we derive four angles per digit directly from the demonstrator's finger movements, keeping bone lengths fixed at their initial values.

\textbf{Data curation.} We draw on approximately 200,000 hours of egocentric demonstrations from our private EgoScale collection, EgoStand (EgoStandard)~\cite{egostand}, and NVIDIA's Human-1M-100K (Human100K)~\cite{groot2,human100k}. A brief tracking failure can invalidate several overlapping chunks while leaving most of a demonstration usable. We therefore screen individual chunks (\mbox{Figure~\ref{fig:paidex-pretraining}}). We require consecutive frames, valid tracks for both hands, and a consistent task-level instruction throughout the chunk.

We reject implausible hand geometry and abrupt changes in bone length between frames. A reach can move every fingertip without changing the grasp. We therefore apply speed and acceleration limits to wrist motion in world coordinates and to finger motion relative to the wrist. We also limit head translation and rotation relative to the initial pose. Since one hand may stabilize an object, we discard a chunk as idle only if all keypoints on both hands remain nearly stationary in world coordinates. Across all three datasets, 60.92\% of candidate chunks pass these checks.

To reduce redundancy, we deduplicate observations in overlapping EgoScale clips by source frame and subsample chunk start times across datasets. Within each chunk, we retain the native frame rate to preserve fast finger movements.

\textbf{Caption generation and alignment.} The same task instruction can call for different movements at different stages. In one paper-cutting demonstration, the left hand steadies the paper while the right positions the scissors. The left hand then repositions the paper as the right opens and closes the blades. If both stages share a caption, the policy can use blade position as a visual shortcut. Our \emph{dense interaction captions} distinguish these stages by naming each hand's action and target. The phrase \emph{position the blades at the edge of the paper} can describe the same interaction across scenes even when the required reach differs.

We annotate timestamped RGB frames in two passes with Qwen3.8-27B~\cite{qwen38}. The model first identifies the task and its main stages from frames sampled sparsely across the demonstration. It then examines windows of up to eight seconds at 1~Hz, using local evidence to determine which hand contacts which object. It starts a new \emph{interaction segment} when the action, target object, or contact state changes. To distinguish a new grasp from an existing one, each caption records the initial scene and contacts, followed by each hand's starting posture, motion, target, and final state.

\begin{samepage}
Interaction segments vary in duration, so a fixed-length action chunk can span a segment boundary. We discard incomplete or repetitive captions and exclude overlapping annotations before matching segments to chunks by source video and timestamp. We require uninterrupted coverage from the observation through the final action frame. Adjacent segments can jointly cover the chunk. We use the caption active at observation time to identify the interaction underway in the input image. In the example above, a chunk beginning at 6.6~s retains the positioning caption even though cutting starts at 7~s.\par
\end{samepage}\par\endgroup

\textbf{Joint training.} The task summary provides the goal, and the local caption specifies the interaction. We provide both as inputs to the policy during pretraining. To associate language with motion through its next-token objective, the backbone predicts discrete wrist and finger tokens. We train the four tokenizers independently and freeze them to keep these targets stable. The action expert learns continuous wrist, finger, and head trajectories through flow matching~\cite{flow,pi0}. To match the information available at inference, we restrict its context to features of the image, language prompt, and hand state. We jointly minimize the flow matching loss plus 0.01 times the mean cross-entropy over valid action tokens.

We augment images with random crops, small rotations, and changes in brightness, contrast, and saturation. We shuffle the scene and hand descriptions and randomly omit field headings to discourage reliance on a fixed template. The motion targets remain unchanged.

\begingroup
\setlength{\parskip}{3pt plus 1pt minus 1pt}
\setlength{\abovedisplayskip}{5pt plus 1pt minus 1pt}
\setlength{\belowdisplayskip}{5pt plus 1pt minus 1pt}
\subsection{Reinforcement Learning with Progress Model}

\begingroup
\setlength{\intextsep}{3pt}
\setlength{\columnsep}{11pt}
\begin{wrapfigure}[21]{r}{75mm}
  \centering
  \includegraphics[width=\linewidth]{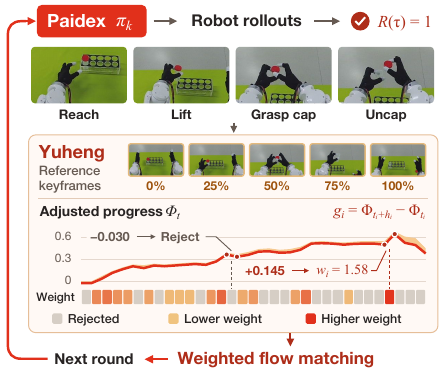}
  \captionsetup{skip=4pt,hypcap=false}
  \caption{\textbf{Progress-guided policy updates.} After robot SFT, Paidex learns from successful rollouts. This example uses a recorded test-tube demonstration. Shading shows the uncertainty penalty. Bars illustrate the weights computed from successive scores.}
  \label{fig:paidex-credit}
\end{wrapfigure}
Dense interaction captions identify what each hand does at each stage of a demonstration. During robot post-training, we face a related problem of credit assignment. A robot may miss a grasp, adjust its fingers, and finally lift the object. Under a binary terminal reward $R(\tau)\in\{0,1\}$, the missed grasp and the recovery receive the same undiscounted return. We use the environment's success signal to select rollouts and local progress gains to decide which action segments to reinforce (Figure~\ref{fig:paidex-credit}).

\textbf{Progress-based credit assignment.} We initialize the policy with supervised fine-tuning on robot demonstrations. In each round, we collect autonomous and expert-corrected rollouts with the current policy and score them offline using Yuheng~\cite{yuheng}. For each task, we select ordered keyframes from a successful demonstration, including the final frame, and assign each a progress value. Given the task instruction and the current observation, Yuheng assigns a probability to each reference keyframe. We compute progress $P_t$ as the probability-weighted mean of the reference values. This shared scale lets us compare executions that reach the same milestone at different times.
\par
\endgroup

A high progress score may reflect work completed before a segment began. To measure the net gain during the segment, we compare progress at its endpoints. Let $\sigma_t$ denote the uncertainty associated with $P_t$. For segment $i$ starting at step $t_i$ and spanning $h_i$ control steps, we define
\[
\Phi_t = P_t - \lambda\sigma_t,
\qquad
g_i = \Phi_{t_i+h_i} - \Phi_{t_i}.
\]
Thus, holding an object near its goal earns no credit if the adjusted score remains unchanged. We set $\lambda=0.5$ and use 16 control steps for expert corrections and up to 24 for autonomous rollouts.

\textbf{Progress-weighted policy optimization.} Our objective is to maximize the probability of task success, \mbox{$J(\theta)=\mathbb{E}_{\tau\sim\pi_\theta}[R(\tau)]$}. We use reward-weighted regression~\cite{rwr} as a surrogate for this objective. We retain rollouts with $R(\tau)=1$ and select segments with $g_i\geq\delta$ within them. Over the selected set $\mathcal{S}$, we minimize the weighted flow matching loss
\[
w_i=\min\{w_{\max},\,w_0+\alpha g_i\},
\qquad
\mathcal{L}_{\mathrm{post}}(\theta)
=\mathbb{E}_{i\sim\mathcal{S}}\!\left[w_i\,\ell_{\mathrm{flow}}(\theta;i)\right].
\]
Here $\ell_{\mathrm{flow}}(\theta;i)$ is the flow matching loss on the valid actions in segment $i$. We set $\delta=0.008$, $w_0=1$, and $\alpha=4$. Larger gains receive greater weight up to $w_{\max}=1.7$, which limits the influence of outliers. We use the updated policy to collect the next round of rollouts. Yuheng scores trajectories offline and adds no computation at deployment.\par\endgroup

\noindent
\begin{minipage}[t]{0.55\linewidth}
\vspace{0pt}%
\subsection{Instruction Evaluation}
\label{sec:paidex-instruction-eval}%
Low trajectory error can mask a policy's reliance on visual cues~\cite{liberocf,langgap}. If a demonstrator picks up the nearer pen, a policy that always reaches for the nearest object could match the demonstration closely. Would it still reach for that pen if the instruction named the other one? We test this by changing one part of the instruction at a time.

\end{minipage}\hfill
\begin{minipage}[t]{0.42\linewidth}
\vspace{3pt}%
\centering
\includegraphics[width=\linewidth]{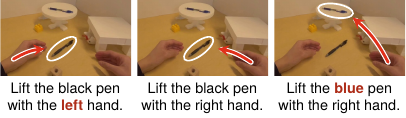}
\captionsetup{font=small,skip=4pt,hypcap=false}
\captionof{figure}{\textbf{Paired instructions.} Arrows show the requested actions. Red words mark changes from the middle instruction.}
\label{fig:paidex-pairs}
\end{minipage}

\begingroup
\linespread{1.025}\selectfont
\setlength{\parskip}{7pt plus 1pt minus 1pt}
\textbf{Paired instructions.} The middle prompt in Figure~\ref{fig:paidex-pairs} asks the right hand to lift the black pen. The prompt on the left keeps the black pen as the target but assigns the reach to the left hand. The prompt on the right keeps the right hand active but redirects it to the blue pen on the stand. These two comparisons separate the choice of \emph{which hand moves} from the choice of \emph{where it moves}.

\textbf{Benchmark construction.} We wrote pairs of grasp-and-lift instructions for frames from the EgoDex test split~\cite{egodex}. We used GPT-6 Astra to select 1,000 pairs based on the initial hand poses and visible objects, with a distinct frame for each pair. We manually reviewed all 1,000 pairs. The final benchmark contains 500 pairs for hand selection and 500 for target selection.

For \emph{hand selection}, we choose an object that appears reachable by either hand. This makes both instructions plausible from the same starting pose. For \emph{target selection}, we choose two objects within plausible reach of the same hand. We exclude objects that lie in nearly the same direction from the fingertips in the image. For example, a reach toward the nearer of two aligned objects could also be the first part of a reach toward the farther one. Figure~\ref{fig:paidex-rings} shows examples of both types of instruction pairs and their distribution across workspaces and source activities.

\par\medskip\noindent\begin{minipage}{\linewidth}
\centering
\includegraphics[width=\linewidth]{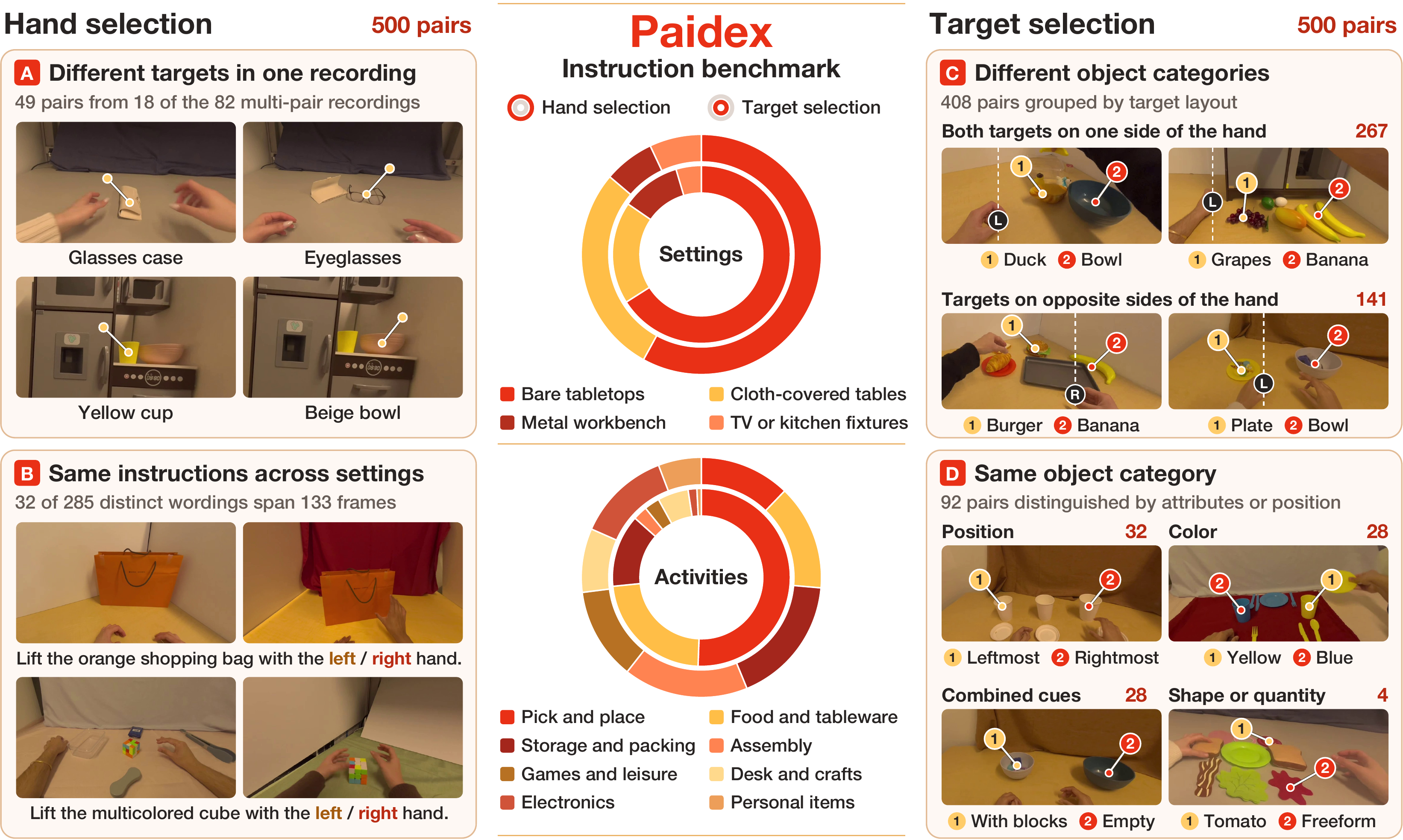}
\captionsetup{font=small,skip=6pt,hypcap=false}
\captionof{figure}{\textbf{Paidex instruction benchmark.} The outer and inner rings show the distribution of hand-selection and target-selection pairs, respectively, by workspace and source activity. (A) Across hand-selection pairs, 12 recordings feature different objects (31 pairs) and six feature different parts (18 pairs). (B) Identical instructions recur across settings. (C) Dashed lines mark the initial horizontal position of the acting hand. (D) Same-category targets differ in position, color, shape, quantity, or a combination of cues.}
\label{fig:paidex-rings}
\end{minipage}\par\smallskip

\textbf{Instruction formats.} We express each request as both a task-level prompt and a dense interaction caption. Both specify the hand, object, and action. The dense caption also describes the initial scene, the role of each hand, and the expected state after the lift. This design lets us vary how much detail the prompt provides while preserving the same two choices.

\textbf{What constitutes a pass?} We generate two open-loop trajectories from the same image and initial hand state, using the same noise sample for both prompts. Independent draws could produce different reaches even if the policy ignored the change in wording. We count a pair as a success only when both predictions satisfy their respective instructions under the same draw. A policy that always uses its right hand therefore fails the hand-selection test even when it correctly answers the prompt requesting the right hand. The test measures hand choice and reach direction over the next 32 steps. It does not establish whether the hand closes around the object or completes the lift.

\par\endgroup
\clearpage
\section{Experiments}

We investigate how language supervision shapes the scaling and generalization of dexterous manipulation policies pretrained on egocentric human demonstrations. We further examine how these capabilities transfer to downstream robotic tasks. Specifically, we seek to answer five questions.

\begin{list}{}{\setlength{\leftmargin}{2.4em}\setlength{\labelsep}{0.7em}\setlength{\itemsep}{2pt}\setlength{\parsep}{0pt}\setlength{\topsep}{1pt}}
  \item[\textcolor{ReportAccent}{\sffamily\bfseries Q1}] How does language supervision affect the scaling of dexterous manipulation with egocentric data?
  \item[\textcolor{ReportAccent}{\sffamily\bfseries Q2}] Do dense interaction captions improve instruction following and generalization to unseen scenes?
  \item[\textcolor{ReportAccent}{\sffamily\bfseries Q3}] How does discrete action supervision improve instruction following, and when do additional visual encoders help?
  \item[\textcolor{ReportAccent}{\sffamily\bfseries Q4}] How effectively can Paidex adapt to new real-world tasks with limited demonstrations, and how much further can reinforcement learning improve its performance?
  \item[\textcolor{ReportAccent}{\sffamily\bfseries Q5}] How does Paidex compare with existing policies across diverse dexterous hands and simulation benchmarks?
\end{list}

\subsection*{Experimental Setup}

\textbf{Training.} Unless otherwise noted, our ablations use Paidex-4B pretrained on 3,000 hours of demonstrations. In the scaling experiments, we vary data volume and model size independently. Each run uses 15,000 training steps and covers one epoch of its own training set.

\textbf{Best-of-$K$ trajectory error.} We evaluate on \emph{EgoDex}~\cite{egodex}, our out-of-distribution (OOD) test set. For each observation, we sample $K=20$ trajectories and compute average and final displacement errors~\cite{argo} relative to the demonstration. We average the minimum of each metric across observations to report minADE@20 and minFDE@20 in centimeters.

\textbf{Instruction following.} For each instruction pair in Section~\ref{sec:paidex-instruction-eval}, we generate two trajectories using the same initial observation and sampling noise. A pair passes only if both predictions satisfy the corresponding criterion below. We report the mean pass rate over four seeds and all pairs for each task.

\begin{list}{}{\setlength{\leftmargin}{2em}\setlength{\labelwidth}{1.6em}\setlength{\labelsep}{0.4em}\setlength{\itemsep}{2pt}\setlength{\parsep}{0pt}\setlength{\topsep}{3pt}}
\item[(1)] \textbf{Hand selection.} For each hand, we average the distance of each keypoint from its initial position over all 21 keypoints and 32 frames. The requested hand must move at least 1~cm on average and at least 0.5~cm farther than the other hand.
\item[(2)] \textbf{Target selection.} We track the centroid of the requested hand's five fingertips. Its mean displacement from the initial position over 32 frames must have a magnitude of at least 1~cm in 3D and 5 pixels in the image. Let $\theta$ be the angle between the directions from the initial projected centroid to the two target centers. The mean image displacement must lie within $45^\circ$ of the requested direction and be closer to it than to the alternative by at least $0.2\theta$.
\end{list}

\subsection{Scaling Dexterous Manipulation with Egocentric Data}

\subsubsection{Expanding Usable Data through Head Motion Prediction}

How much egocentric data we can use for pretraining depends in part on how we handle viewpoint changes. Strict limits on head motion can exclude valid demonstrations when people lean forward or turn to follow an object. Relaxing these limits lets us retain \textbf{65.76\% more pretraining examples}. We jointly predict head motion and hand trajectories to help the policy distinguish hand movement from changes in viewpoint.

\par\smallskip\noindent\begin{minipage}{\linewidth}
\captionsetup{position=top,skip=10pt,justification=justified,singlelinecheck=false,hypcap=false}
\captionof{table}{\textbf{Head motion prediction under strict and relaxed filtering.} The limits apply to head translation and rotation relative to the initial pose.}\label{tab:paidex-augmentation}
\centering\small\setlength{\tabcolsep}{6pt}\PaidexTableSpacing
\begin{tabular}{lcccccc}
\toprule
Predict head & Translation & Rotation & Hand (\%) & Target (\%) & minADE@20 (cm) & minFDE@20 (cm) \\
\midrule
No & 3 cm & $5^\circ$ & 42.90 & 16.14 & 4.074 & 4.730 \\
No & 20 cm & $20^\circ$ & 39.16 & 15.32 & 4.625 & 5.218 \\
\midrule
Yes & 3 cm & $5^\circ$ & 44.72 & 18.31 & \textbf{4.031} & \textbf{4.651} \\
Yes & 20 cm & $20^\circ$ & \textbf{55.34} & \textbf{25.57} & 4.282 & 4.813 \\
\bottomrule
\end{tabular}
\end{minipage}\par\smallskip

Without head prediction, relaxing the filter lowers both hand and target selection pass rates (Table~\ref{tab:paidex-augmentation}). Joint prediction reverses this trend and limits the increase in trajectory error, suggesting that the policy can learn from the extra data with less sensitivity to viewpoint changes.

\begingroup
\linespread{0.982}\selectfont
\setlength{\parskip}{2.7pt plus 0.6pt minus 0.6pt}
\subsubsection{Does more data always help?}

\par\vspace{2pt}\noindent\begin{minipage}{\linewidth}
Relaxing the head motion limits lets us recover valid reaches from a wider range of viewpoints. What happens when we expand the dataset by accepting less reliable action targets? We restore all chunks rejected by the track validity check in Figure~\ref{fig:paidex-pretraining} for incomplete windows or invalid hand tracks.
\par\smallskip
\captionsetup{position=top,skip=6pt,justification=justified,singlelinecheck=false,hypcap=false}
\captionof{table}{\textbf{Data quality and scale.} Removing the \emph{Track validity} filter in Figure~\ref{fig:paidex-pretraining} restores 18.81\% of all candidate chunks, increasing the size of the filtered training set by an estimated 30.95\%.}\label{tab:paidex-data-quality}
\centering\small\setlength{\tabcolsep}{6pt}\PaidexTableSpacing
\begin{tabular}{cccccc}
\toprule 
Track validity filter & Data increase & Hand (\%) & Target (\%) & minADE@20 (cm) & minFDE@20 (cm) \\
\midrule
{\usefont{U}{pzd}{m}{n}\char51} & 0\% & \textbf{55.34} & \textbf{25.57} & \textbf{4.282} & \textbf{4.813}  \\
{\usefont{U}{pzd}{m}{n}\char55} & $+30.95\%$ & 46.18 & 18.92 & 4.937 & 5.584 \\
\bottomrule
\end{tabular}
\end{minipage}\par\vspace{1pt}

Adding back the rejected chunks lowers hand and target selection pass rates by 9.16 and 6.65 percentage points, respectively (Table~\ref{tab:paidex-data-quality}). Both displacement errors also increase. A tracking error can change which hand appears to move, weakening the link between the instruction and the recorded action. In this case, the estimated 30.95\% increase in training data does not compensate for the loss in supervision quality. These results suggest that the gains from scaling depend on how reliably the added demonstrations link instructions to actions.

\subsubsection{Data Scaling}

We next ask whether a larger pool of demonstrations leads to sustained gains in generalization. We compare four data scales at a fixed model size and training budget, measuring Best-of-$K$ trajectory error and paired instruction following on EgoDex.

Figure~\ref{fig:paidex-data-scale} shows how the two metrics diverge as training progresses. Trajectory errors fall rapidly and level off at similar values across all four data scales. The gap in instruction following widens late in training. For example, the 25\% and 50\% subsets yield nearly identical paired pass rates two-thirds of the way through training. The pass rate then declines on the smaller subset and continues to rise on the larger one. Moving from 50\% to the full dataset further increases the final pass rate, even as trajectory error changes little.

\par\vspace{2pt}\noindent\begin{minipage}{\linewidth}
\centering\includegraphics[width=0.91\linewidth]{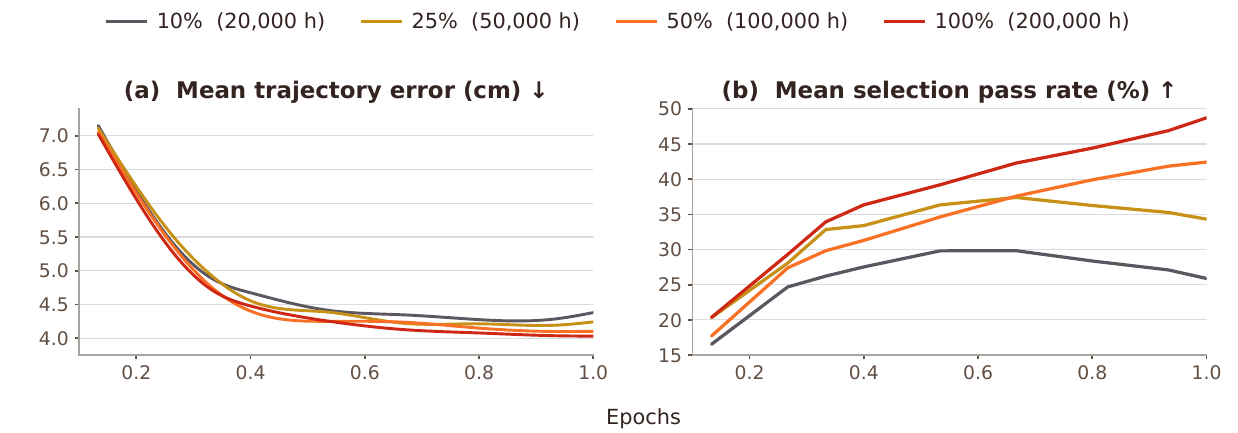}
\captionsetup{font=small,skip=4pt,hypcap=false}
\captionof{figure}{\textbf{Data scaling.} (a) Mean of minADE@20 and minFDE@20. (b) Mean of hand and target selection pass rates. The horizontal axis shows progress through one epoch of each subset (15,000 steps).}\label{fig:paidex-data-scale}
\end{minipage}\par\vspace{2pt}

One possible explanation is the \emph{visual shortcut} described in the introduction. If people usually pick up the nearer object when clearing a table, a policy can often predict the next reach from proximity alone. Repeated exposure to the same scenes can reinforce this shortcut. A more diverse dataset can weaken it. In similar layouts, people may choose different objects depending on their goal. Across layouts, reaching for the same object may require a different movement. Dense interaction captions identify the acting hand and target in each case, allowing the policy to use language to select the action and vision to adapt the movement.

A policy may learn to generate a particular reach well before it learns to select that reach reliably on command. A policy that usually reaches for the nearer object can still achieve low minADE@20 if one sample matches a demonstrated reach for the farther object. Passing the paired test requires the policy to redirect its reach when only the requested target changes. Additional data can therefore improve how reliably the policy follows instructions even after Best-of-$K$ trajectory error appears to saturate.

\subsubsection{Model Scaling}

We next ask whether increasing model capacity improves instruction following when the training data are held fixed. We train Paidex-2B, Paidex-4B, and Paidex-9B for one epoch on the same demonstrations. We scale the policy as a whole, since a wider backbone also increases the size of the projections in the action expert (Table~\ref{tab:paidex-sizes}).

At the final checkpoint, the mean paired pass rate increases from Paidex-2B to Paidex-4B and again to Paidex-9B (Figure~\ref{fig:paidex-model-scale}). The 4B and 9B models have similar final Best-of-$K$ trajectory errors, yet the 9B model more often follows both instructions in a pair.

\par\vspace{2pt}\noindent\begin{minipage}{\linewidth}
\centering
\includegraphics[width=0.91\linewidth]{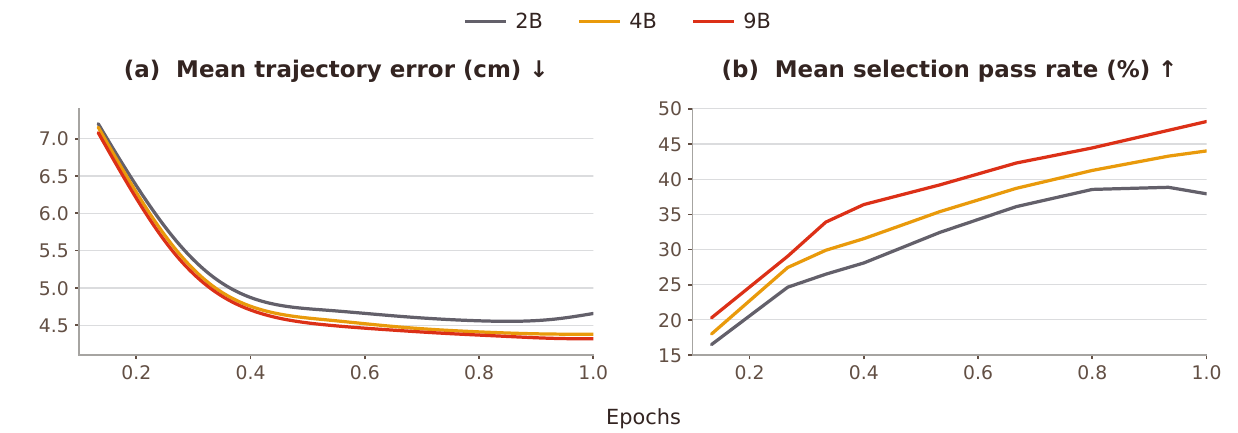}
\captionsetup{font=small,skip=4pt,hypcap=false}
\captionof{figure}{\textbf{Model scaling at fixed data volume.}}\label{fig:paidex-model-scale}
\end{minipage}\par\vspace{2pt}

One possible explanation is that the visual cues needed to generate a plausible reach are often shared by several competing actions. In Figure~\ref{fig:paidex-pairs}, the positions of the hands and pens constrain how to reach either pen. The instruction determines which hand should act on which object. Changing the requested hand should leave the target unchanged, whereas changing the pen color should redirect the same hand. A larger model may better preserve these distinctions in the features passed to the action expert, reducing interference between instructions that share the same image and differ by a single word.

This difference in reliability can be hard to detect with Best-of-$K$ trajectory error. Two policies can each produce one close match to a demonstration even if only one consistently selects the requested hand and target. Passing an instruction pair requires both predictions to be correct under the same sampling noise. Once trajectory errors converge, paired instruction following can therefore be a more sensitive measure of how model capacity affects language-conditioned action selection.

\subsubsection{The Role of Language Supervision in Scaling}

\textbf{The value of scaling depends on how well the supervision explains the growing diversity of human actions.} Figures~\ref{fig:paidex-data-scale} and~\ref{fig:paidex-model-scale} show that instruction following continues to improve with data and model size even as Best-of-$K$ trajectory error levels off. We hypothesize that language helps the policy learn which of several plausible movements to select in a given scene.

\par\vspace{2pt}\noindent\begin{minipage}{\linewidth}
\centering\includegraphics[width=0.84\linewidth]{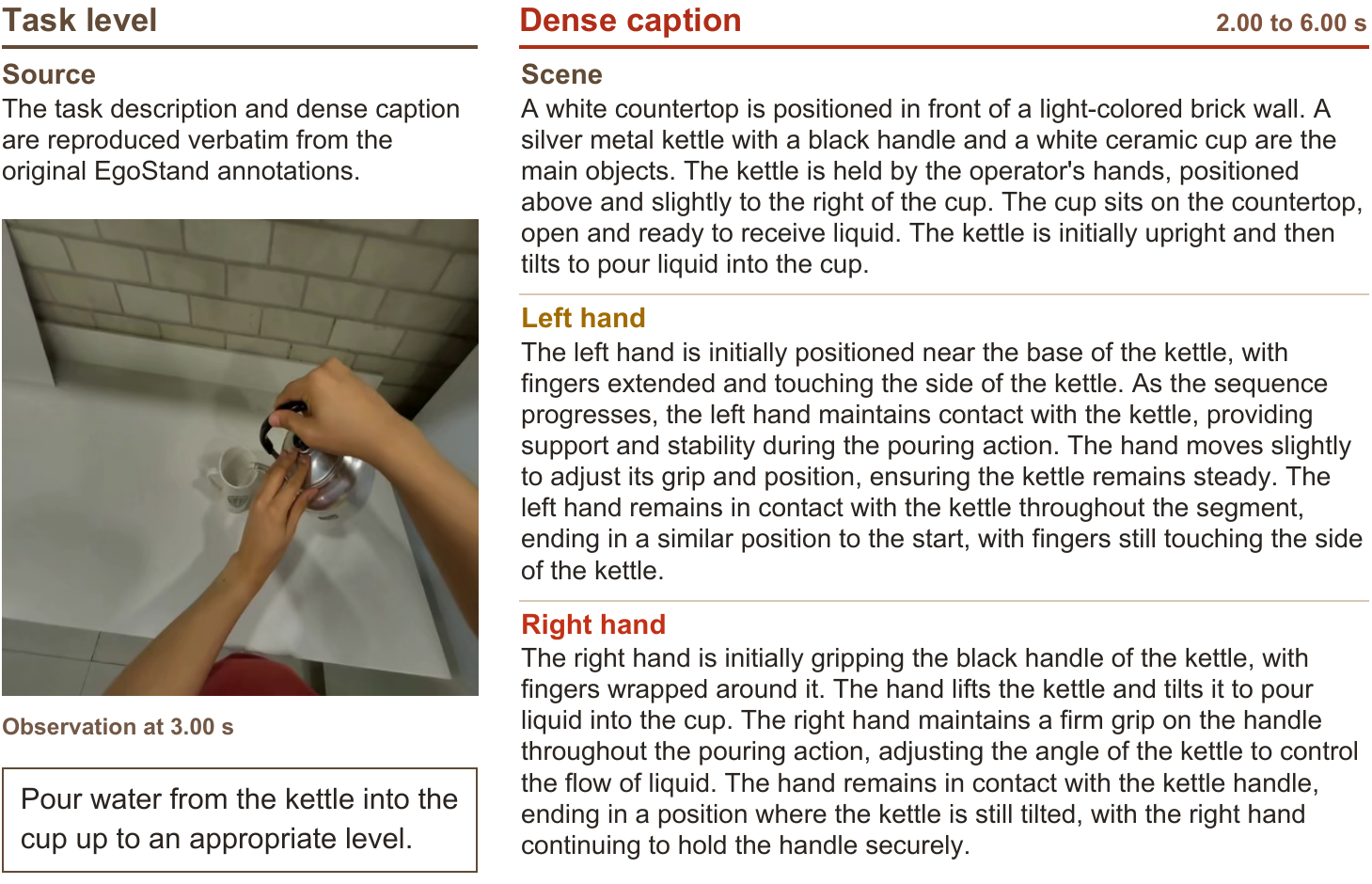}
\captionsetup{font=small,skip=4pt,hypcap=false}
\captionof{figure}{\textbf{Bimanual pouring in EgoStand}~\cite{egostand}. The task description identifies the kettle and the cup. The dense caption also specifies where each hand makes contact and how each contributes to the pour.}\label{fig:paidex-caption}
\end{minipage}\par\vspace{2pt}

Consider the bimanual pour in Figure~\ref{fig:paidex-caption}. The left hand steadies the kettle while the right hand tilts it. The same task description would apply if the hands exchanged roles. Adding more demonstrations of both arrangements increases the range of motions paired with the same words. If the handle usually appears on the right, a policy can still exploit a \emph{visual shortcut} by predicting a right-handed pour from the layout alone. A larger model may simply learn more such associations.

\par\vspace{2pt}\noindent\begin{minipage}{\linewidth}
\captionsetup{position=top,skip=6pt,justification=justified,singlelinecheck=false,hypcap=false}
\captionof{table}{\textbf{Caption granularity at fixed data volume.} Displacement errors are in centimeters.}\label{tab:paidex-dense}
\centering\small\setlength{\tabcolsep}{6pt}\PaidexTableSpacing
\begin{tabular}{lcccc}
\toprule
Captions & minADE@20 $\downarrow$ & minFDE@20 $\downarrow$ & Hand (\%) $\uparrow$ & Target (\%) $\uparrow$ \\
\midrule
Task-level & 4.891 & 5.326 & 13.17 & 10.47 \\
Dense & \textbf{4.282} & \textbf{4.813} & \textbf{55.34} & \textbf{25.57} \\
\bottomrule
\end{tabular}
\end{minipage}\par\vspace{2pt}

Dense captions improve hand and target selection by 42.17 and 15.10 percentage points, respectively, and reduce both displacement errors (Table~\ref{tab:paidex-dense}). The larger gain in hand selection is consistent with the pouring example. The task description already names the objects but leaves the division of labor between the hands implicit.

This fixed-scale comparison suggests how language supervision can make data and model scaling complementary. In a more diverse dataset, the same visual cue can precede several different actions. Dense captions make those differences predictable from the instruction. Greater model capacity may then help the policy learn which aspects of a skill to preserve across scenes and which movements to adapt to the local geometry. In this way, the policy can follow the same instruction in an unfamiliar layout and respond to a different instruction in an otherwise unchanged scene.

\subsection{Generalization Across Instructions and Scenes}\label{sec:generalization}

A policy should respond to changes in intent, remain robust to variations in expression, and adapt its movements to changes in the scene.

\subsubsection{Instruction Following Across Models}\label{sec:paidex-instruction-models}

Common evaluation metrics, such as trajectory prediction error and task success rate, can reward policies that exploit visual cues or learned action priors. Few benchmarks directly test whether a policy changes its action in response to a change in instruction while the visual observation remains fixed.

To investigate this question, we evaluate Paidex and four existing policies on our paired instruction benchmark (Section~\ref{sec:paidex-instruction-eval}), using both dense and task-level prompts. For each baseline, we use its original weights, hand and arm configuration, and coordinate frame. To accommodate differences in action representations across embodiments, we evaluate the baselines using only their predicted end-effector positions.

\par\vspace{2pt}\noindent\begin{minipage}{\linewidth}
\captionsetup{position=top,skip=6pt,justification=justified,singlelinecheck=false,hypcap=false}
\captionof{table}{\textbf{Instruction following on EgoDex.} Paired pass rates (\%) for hand and target selection with two prompt formats. Each task contains 500 pairs. A pair passes only if the policy follows both instructions.}\label{tab:paidex-instruction-models}
\centering\small\setlength{\tabcolsep}{7pt}\PaidexTableSpacing
\begin{tabular}{@{}lcccc@{}}
\toprule
 & \multicolumn{2}{c}{\textbf{Dense}} & \multicolumn{2}{c}{\textbf{Task-level}} \\
\cmidrule(lr){2-3}\cmidrule(lr){4-5}
Model & Hand $\uparrow$ & Target $\uparrow$ & Hand $\uparrow$ & Target $\uparrow$ \\
\midrule
$\pi_{0.5}$~\cite{pi05} & 0.32 & 0.28 & 0.64 & 1.33 \\
OpenWAM-$\alpha$~\cite{openwam} & 0.99 & 0.00 & 8.43 & 0.30 \\
Phoenix-MWA~\cite{phoenix} & 0.57 & 0.00 & 4.21 & 1.30 \\
TouchWAM-Pretrain~\cite{touchwam} & 21.88 & 2.68 & 31.79 & 3.07 \\
\midrule
Paidex & \textbf{55.34} & \textbf{25.57} & \textbf{48.51} & \textbf{19.39} \\
\bottomrule
\end{tabular}
\end{minipage}\par\vspace{2pt}

The results reveal a substantial gap in the instruction-following capabilities of existing policies (Table~\ref{tab:paidex-instruction-models}). Even the strongest baseline, TouchWAM, achieves a paired pass rate of only 31.79\% for hand selection and 3.07\% for target selection with task-level prompts. Providing more detailed instructions does not resolve this limitation. With dense prompts, no baseline exceeds 22\% for hand selection or 3\% for target selection. These results suggest that existing policies struggle to translate even simple changes in language into corresponding changes in action.

Paidex substantially improves instruction following across both prompt formats, reaching 55.34\% for hand selection and 25.57\% for target selection with dense prompts. Nevertheless, even Paidex fails to follow both instructions in most target selection pairs. This highlights the importance of explicitly evaluating instruction following as a distinct capability and suggests that grounding language in dexterous actions remains an open challenge.

\subsubsection{Following Different Instructions in the Same Scene}

A correct reach for the nearest object could reflect a \emph{visual shortcut}~\cite{liberocf,langgap}. We therefore test two incompatible requests with the image, initial hand state, and sampling noise held fixed. A policy that ignores the instruction cannot satisfy both.

In the first column of Figure~\ref{fig:paidex-cross-scene}, the predicted reach switches hands while the target remains the same ball. In the middle columns, the left hand reaches for either the plate or the pastry. Switching targets reverses the horizontal motion in scene A. In scene B, both objects lie to the right, but the hand reaches diagonally upward for the plate and almost horizontally for the pastry.

\par\vspace{2pt}\noindent\begin{minipage}{\linewidth}
\centering\includegraphics[width=1\linewidth]{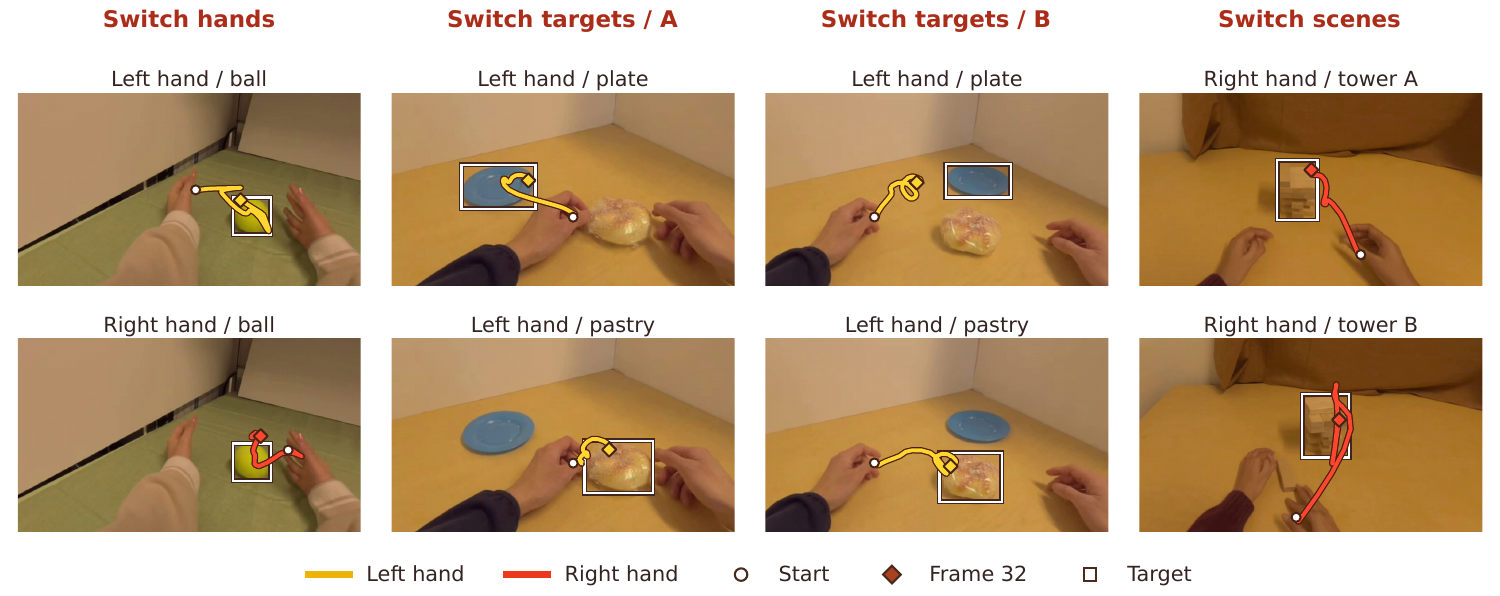}
\captionsetup{font=small,skip=4pt,hypcap=false}
\captionof{figure}{\textbf{Fingertip trajectories across hands, targets and scenes.} Rows in each of the first three columns share an initial image. Curves trace the projected fingertip centroid for the fourth sample, with both endpoints preserved during smoothing.}\label{fig:paidex-cross-scene}
\end{minipage}\par\vspace{2pt}

Under dense supervision, paired pass rates reach 55.34\% for hand selection and 25.57\% for target selection (Table~\ref{tab:paidex-dense}). Scene B illustrates the extra precision that target selection can require. The policy must distinguish two nearby objects on the same side of the hand.

\subsubsection{Generalization Across Linguistic Variations}

\textbf{Transfer across prompt formats.} We evaluate both policies with dense and task-level prompts (Table~\ref{tab:paidex-prompt}). With dense prompts, training on dense captions improves hand and target selection by 42.17 and 15.10 percentage points, respectively. With task-level prompts, the gains are 36.15 and 15.20 points.

\par\vspace{2pt}\noindent\begin{minipage}{\linewidth}
\captionsetup{position=top,skip=6pt,justification=justified,singlelinecheck=false,hypcap=false}
\captionof{table}{\textbf{Cross-format evaluation.} Each cell shows paired pass rates (\%) for hand selection / target selection.}\label{tab:paidex-prompt}
\centering\small
\PaidexTableSpacing
\newcommand{\PromptPair}[2]{\makebox[2.9em][r]{#1}\,\textcolor{ReportMuted}{/}\,\makebox[2.9em][l]{#2}}
\setlength{\tabcolsep}{6pt}
\begin{tabular}{lcc}
\toprule
 & \multicolumn{2}{c}{\textbf{Training captions}} \\
\cmidrule{2-3}
\textbf{Inference prompt} & \multicolumn{1}{c}{Dense} & \multicolumn{1}{c}{Task-level} \\
\midrule
Dense & \PromptPair{\textbf{55.34}}{\textbf{25.57}} & \PromptPair{13.17}{10.47}\tabularnewline
Task-level & \PromptPair{\textbf{48.51}}{\textbf{19.39}} & \PromptPair{12.36}{4.19}\tabularnewline
\bottomrule
\end{tabular}
\end{minipage}\par\vspace{2pt}

\textbf{From visual to linguistic shortcuts.} For the policy trained on dense captions, switching from dense to task-level prompts lowers hand and target selection by 6.83 and 6.18 percentage points, respectively. The prompts differ in both content and structure. Does the policy use the additional detail, or has it learned a regularity of the template? Just as proximity can predict the target in a familiar scene, sentence position can predict the acting hand in a familiar prompt. If the left hand is always described first, the position of the verb \emph{reach} can tell the policy which hand to move even if it ignores the hand names. We call this a \emph{linguistic shortcut}.

\textbf{Testing sensitivity to order.} Exchanging the words \emph{left} and \emph{right} changes the requested action. Exchanging the two complete sentences preserves it. To isolate the effect of position, we reorder the scene and hand descriptions at inference, keeping each sentence intact. We compare policies trained with fixed and randomized order.

\par\vspace{2pt}\noindent\begin{minipage}{\linewidth}
\captionsetup{position=top,skip=6pt,justification=justified,singlelinecheck=false,hypcap=false}
\captionof{table}{\textbf{Description order during training and inference.} Both metrics report paired pass rates.}\label{tab:paidex-order}
\centering\small\setlength{\tabcolsep}{6pt}\PaidexTableSpacing
\begin{tabular}{lccc}
\toprule
Training order & Inference order & Hand selection (\%) $\uparrow$ & Target selection (\%) $\uparrow$ \\
\midrule
Fixed & Fixed & \textbf{55.34} & \textbf{25.57} \\
Fixed & Shuffled & 45.21 & 10.61 \\
\midrule
Shuffled & Fixed & 53.18 & 23.94 \\
Shuffled & Shuffled & 54.34 & 22.21 \\
\bottomrule
\end{tabular}
\end{minipage}\par\vspace{2pt}

Reordering reduces the target selection pass rate by 14.96 percentage points after fixed-order training and by only 1.73 points after randomized training (Table~\ref{tab:paidex-order}). The absolute change in hand selection falls from 10.13 to 1.16 points. Sentence order can also provide a shortcut for target selection when the scene description names several objects and the action description refers to just one. Randomizing the order makes position a less reliable cue. The resulting policy is less sensitive to where the request appears in the prompt.

\subsubsection{Following the Same Instruction Across Scenes}

The middle columns of Figure~\ref{fig:paidex-cross-scene} separate the effects of language and layout. Within a column, the scene stays fixed while the target changes. Across a row, the requested hand and object stay fixed while the layout changes. The second comparison tests whether the policy associates an object name with a fixed direction.

\par\vspace{2pt}\noindent\begin{minipage}{\linewidth}
\captionsetup{position=top,skip=6pt,justification=justified,singlelinecheck=false,hypcap=false}
\captionof{table}{\textbf{Left-hand reaches in Figure~\ref{fig:paidex-cross-scene}.} Displacement at frame 32 is positive rightward and downward. Angles measure deviation from each target direction. Bold marks the requested target.}\label{tab:paidex-consistency}
\centering\small\setlength{\tabcolsep}{6pt}\PaidexTableSpacing
\begin{tabular}{llrrrr}
\toprule
Scene & Request & $\Delta x$ (px) & $\Delta y$ (px) & Angle to plate & Angle to pastry \\
\midrule
A & Plate & $-62.55$ & $-51.50$ & \textbf{17.35}$^\circ$ & 145.39$^\circ$ \\
A & Pastry & $+50.37$ & $-18.95$ & 137.26$^\circ$ & \textbf{25.47}$^\circ$ \\
\midrule
B & Plate & $+59.31$ & $-48.20$ & \textbf{19.87}$^\circ$ & 47.55$^\circ$ \\
B & Pastry & $+106.71$ & $+4.54$ & 21.67$^\circ$ & \textbf{6.01}$^\circ$ \\
\bottomrule
\end{tabular}
\end{minipage}\par\vspace{2pt}

The plate lies to the left of the hand in scene A and to its right in scene B. The horizontal displacement changes sign, yet the reach stays within $20^\circ$ of the target direction in both scenes (Table~\ref{tab:paidex-consistency}). For the pastry, both reaches go right, but the horizontal displacement more than doubles in scene B. In the last column of Figure~\ref{fig:paidex-cross-scene}, the right hand approaches the tower from different starting positions. These examples illustrate how the same request can preserve the choice of target while allowing the motion to adapt to the scene.

\subsection{Discrete Action Supervision and Additional Visual Encoders}

The paired tests in Section~\ref{sec:generalization} require the policy to connect the hand and object named in an instruction to a specific movement. We investigate how a pretrained vision-language backbone can support this choice. We first ask what the backbone learns when it predicts actions directly. We then examine when a second visual encoder provides useful cues about the interaction.

\subsubsection{Discrete Action Supervision for Continuous Control}

With flow matching alone, the backbone receives gradients through the continuous action expert. Discrete action prediction gives the backbone a direct way to learn from demonstrations~\cite{rt2,openvla,fast,ki}. By predicting wrist and finger tokens from the image, instruction, and hand state, the VLM can use its next-token prediction objective to learn which motion the instruction calls for. Does this supervision improve the trajectories that the continuous expert generates?

\noindent\begin{minipage}[t]{0.55\linewidth}
\vspace{0pt}%
\textbf{Training objectives.} We compare three training schemes on the same demonstrations (Figure~\ref{fig:paidex-training-objectives}). The baseline uses flow matching alone. In two-stage training, we train the VLM to predict action tokens, freeze the resulting backbone, and then train the continuous expert. In joint training, both losses update the backbone throughout pretraining. The two schemes with discrete supervision use the same frozen action tokenizers.
\end{minipage}\hfill
\begin{minipage}[t]{0.42\linewidth}
\vspace{3pt}%
\centering
\includegraphics[width=\linewidth]{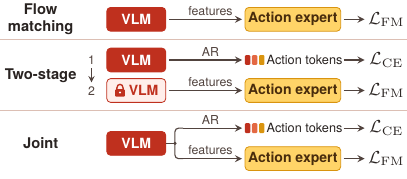}
\captionsetup{font=small,skip=4pt,hypcap=false}
\captionof{figure}{\textbf{Training objectives.} The lock marks a frozen VLM. AR denotes autoregressive prediction.}\label{fig:paidex-training-objectives}
\end{minipage}\par\vspace{2pt}

All three policies use the continuous expert at inference. It receives the backbone features and a projection of the current hand state. The expert has no access to action tokens during training or inference. This design tests whether the expert benefits from the representations learned through token prediction.

\par\vspace{2pt}\noindent\begin{minipage}{\linewidth}
\captionsetup{position=top,skip=6pt,justification=justified,singlelinecheck=false,hypcap=false}
\captionof{table}{\textbf{Effect of discrete supervision on the continuous expert.} Hand and Target report paired pass rates. Displacement errors are in centimeters.}\label{tab:paidex-joint}
\centering\small\setlength{\tabcolsep}{6pt}\PaidexTableSpacing
\begin{tabular}{lccccc}
\toprule
Training & Token loss & Hand (\%) $\uparrow$ & Target (\%) $\uparrow$ & minADE@20 $\downarrow$ & minFDE@20 $\downarrow$ \\
\midrule
Flow matching & None & 46.68 & 14.50 & 4.319 & 4.983 \\
Two stages & Stage 1 & 50.38 & 18.93 & 4.308 & 4.830 \\
\textbf{Joint} & Throughout & \textbf{55.34} & \textbf{25.57} & \textbf{4.282} & \textbf{4.813} \\
\bottomrule
\end{tabular}
\end{minipage}\par\vspace{2pt}

The largest gain from joint training is in target selection (Table~\ref{tab:paidex-joint}). Relative to flow matching alone, the paired pass rate rises from 14.50\% to 25.57\%, a relative increase of about 76\%. Hand selection improves by 8.66 percentage points. In the same comparison, minADE@20 decreases by less than 1\%. This pattern echoes the scaling results. The ability to select the requested action can improve substantially even when Best-of-$K$ trajectory error changes little.

The two-stage policy also improves both pass rates over flow matching alone. This suggests that a separately trained expert can use information about the intended action encoded during token prediction. Joint training improves target selection by a further 6.64 percentage points over two-stage training. One possible explanation is that the two objectives continue to shape the same features. Token prediction rewards distinguishing the requested actions, while flow matching allows the backbone to adapt those features to the demands of continuous control.

\textbf{Action generation.} If predicting action tokens improves instruction following, should the policy also decode those tokens at inference? We use a single jointly trained checkpoint to separate the effects of reconstruction and token prediction. First, we encode the continuous expert's trajectory with residual vector quantization (RVQ)~\cite{vqbet} and reconstruct it. We then keep the RVQ decoder fixed and replace the encoded trajectory with the tokens predicted by the VLM.

\par\vspace{2pt}\noindent\begin{minipage}{\linewidth}
\captionsetup{position=top,skip=6pt,justification=justified,singlelinecheck=false,hypcap=false}
\captionof{table}{\textbf{Action generation from a single jointly trained checkpoint.} Both token paths use the same RVQ decoder.}\label{tab:paidex-decoding}
\centering\small\setlength{\tabcolsep}{6pt}\PaidexTableSpacing
\begin{tabular}{lcccc}
\toprule
Decoding method & Hand (\%) $\uparrow$ & Target (\%) $\uparrow$ & minADE@20 $\downarrow$ & minFDE@20 $\downarrow$ \\
\midrule
\textbf{Continuous action expert} & \textbf{55.34} & \textbf{25.57} & 4.282 & 4.813 \\
RVQ reconstruction of expert output & 55.04 & 25.38 & - & - \\
Decoding tokens predicted by the VLM & 38.60 & 15.90 & \textbf{4.043} & \textbf{4.177} \\
\bottomrule
\end{tabular}
\end{minipage}\par\vspace{2pt}

RVQ reconstruction lowers the hand and target pass rates by just 0.30 and 0.19 percentage points, respectively (Table~\ref{tab:paidex-decoding}). Decoding the VLM's predicted tokens lowers them by a further 16.44 and 9.48 points. The small reconstruction gap suggests that the discrete representation can preserve the expert's choice of hand and target. Predicting a sequence that produces the intended motion is more challenging. The hand and target pass rates alone do not tell us whether the fingers make contact precisely enough to lift the object.

\textbf{Closed-loop precision grasping.} On Bench2Dex~\cite{bench2dex}, two 4B policies control dual UR5 arms with Wuji hands from three camera views, robot state, and an instruction. \textbf{Paidex-AR} autoregressively predicts 128 RVQ tokens for a VAE to decode. \textbf{Paidex-AE} uses the continuous action expert. Latched stage completion rate (LSCR) counts each stage once completed with its prerequisites met, even if the object later slips.

\noindent\begin{minipage}{\linewidth}
\captionsetup{position=top,skip=5pt,hypcap=false}
\captionof{table}{\textbf{Bimanual packing on Bench2Dex.} LSCR (\%) over 50 trials per task in the \emph{None} condition. The mean weights both tasks equally. The task-specific $\pi_{0.5}$ results are published aggregates~\cite{benchboard}.}\label{tab:paidex-packing}
\centering\small\setlength{\tabcolsep}{10pt}\PaidexTableSpacing
\begin{tabular}{lrrr}
\toprule
Policy & Seasoning packing & Ball packing & Mean \\
\midrule
$\pi_{0.5}$~\cite{pi05} & 59.33 & 16.00 & 37.67 \\
Paidex-AR & 62.50 & 24.75 & 43.63 \\
\textbf{Paidex-AE} & \textbf{100.00} & \textbf{87.50} & \textbf{93.75} \\
\bottomrule
\end{tabular}
\end{minipage}\par\vspace{2pt}

Mean LSCR rises from 37.67\% for the published $\pi_{0.5}$ baseline to 43.63\% for Paidex-AR and 93.75\% for Paidex-AE (Table~\ref{tab:paidex-packing}). Paidex-AE leads Paidex-AR by 37.50 points on seasoning packing and 62.75 on ball packing, where Paidex-AR completes about a quarter of the stages on average.

\noindent\begin{minipage}{\linewidth}
\centering
\includegraphics[width=0.96\linewidth]{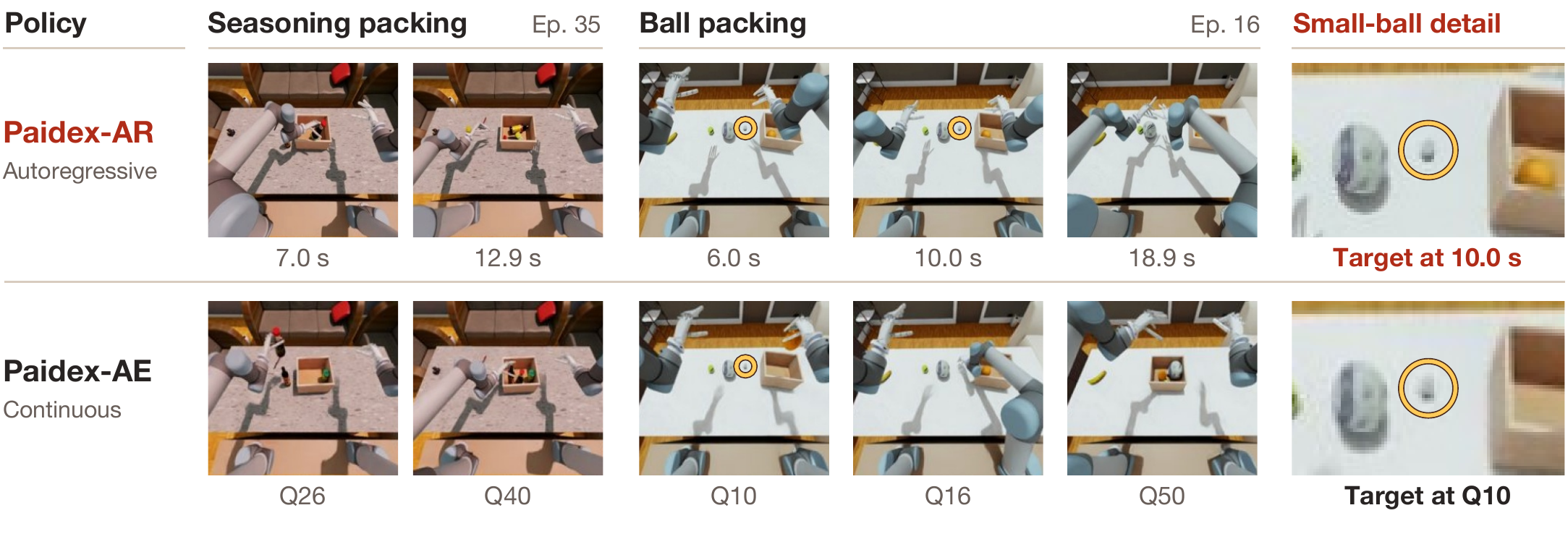}
\captionsetup{position=bottom,font=small,skip=4pt,hypcap=false}
\captionof{figure}{\textbf{Small-object grasping in matched scenes.} Gold circles and enlarged views highlight the small pale ball between the gray ball and the box. Each row follows its own timeline in seconds (s) or policy queries (Q).}\label{fig:paidex-packing-rollouts}
\end{minipage}\par\vspace{2pt}

Figure~\ref{fig:paidex-packing-rollouts} illustrates where execution breaks down. In the ball-packing episode, Paidex-AR picks up the orange ball and places it in the box, but fails to grasp the much smaller pale ball beside the box. The smaller ball leaves less room for error in fingertip placement during hand closure. Paidex-AR completes only the first of four stages, whereas Paidex-AE completes all four in the same scene.

The seasoning episode illustrates a different failure that LSCR can conceal. Both policies earn credit for all three stages, but only one stage remains satisfied at the end of the Paidex-AR rollout. A policy can therefore receive full credit even when later actions undo earlier placements.

Together, these results favor the continuous action expert for closed-loop execution in our setting. The two policies also differ in training duration (1,250 steps for Paidex-AR versus 30,000 for Paidex-AE) and task coverage. The observed gap therefore reflects the full training and execution setup, and we cannot attribute it solely to the choice of action representation.

\subsubsection{The Role of Additional Visual Encoders}

\noindent\begin{minipage}[c]{.55\linewidth}
\setlength{\parskip}{7pt}
The value of additional visual features may depend on what the instruction leaves implicit. In the pouring example in Figure~\ref{fig:paidex-caption}, the task description names the kettle and cup. The policy must infer which hand tilts the kettle from cues such as finger placement and contact with the handle. A dense interaction caption specifies the role of each hand directly. How much does a second visual encoder contribute in~each~setting?

We retain the VLM's native visual encoder and concatenate its features with those of an additional encoder at each spatial location (Figure~\ref{fig:paidex-vision-fusion}). We evaluate five additional encoders with task-level captions. We then repeat the comparison with dense captions for MAE, which performs best on both selection tests in the task-level setting. We report changes relative to the native encoder within each setting.
\end{minipage}\hfill
\begin{minipage}[c]{.415\linewidth}
\centering
\includegraphics[width=\linewidth]{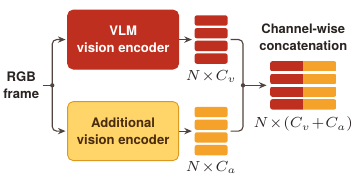}
\captionsetup{font=small,skip=6pt,hypcap=false,justification=raggedright,singlelinecheck=false}
\captionof{figure}{\textbf{Visual feature fusion.} We concatenate features from both encoders at each spatial~location.}
\label{fig:paidex-vision-fusion}
\end{minipage}\par\vspace{2pt}

\par\vspace{2pt}\noindent\begin{minipage}{\linewidth}
\captionsetup{position=top,skip=6pt,justification=justified,singlelinecheck=false,hypcap=false}
\captionof{table}{\textbf{Additional visual features.} Backbone denotes the native visual encoder alone. All other rows add a second encoder. Displacement errors are in centimeters.}\label{tab:paidex-encoders}
\centering\small\setlength{\tabcolsep}{6pt}\PaidexTableSpacing
\begin{tabular}{lccccc}
\toprule
Granularity & Encoder & Hand (\%) $\uparrow$ & Target (\%) $\uparrow$ & minADE@20 $\downarrow$ & minFDE@20 $\downarrow$ \\
\midrule
Task-level & Backbone & 23.17 & 10.19 & 5.429 & 5.959 \\
Task-level & MAE~\cite{mae} & \textbf{36.53} & \textbf{19.04} & 5.380 & 5.859 \\
Task-level & DINOv3~\cite{dinov3} & 34.87 & 18.87 & 5.391 & 5.963 \\
Task-level & VGGT~\cite{vggt} & 29.72 & 18.58 & 5.424 & 5.914 \\
Task-level & V-JEPA~\cite{vjepa} & 26.05 & 16.48 & 5.210 & \textbf{5.734} \\
Task-level & Phoenix~\cite{phoenix} & 30.02 & 17.27 & \textbf{5.205} & 5.993 \\
\midrule
Dense & Backbone & \textbf{55.34} & \textbf{25.57} & \textbf{4.282} & \textbf{4.813} \\
Dense & MAE~\cite{mae} & 50.74 & 15.77 & 4.407 & 5.207 \\
\bottomrule
\end{tabular}
\end{minipage}\par\vspace{2pt}

\textbf{Task-level captions.} All five additional encoders improve both hand and target selection (Table~\ref{tab:paidex-encoders}). MAE gives the largest gains, raising the paired pass rates by 13.36 and 8.85 percentage points, respectively. Phoenix achieves the lowest minADE@20 in this group. The encoder that gives the closest trajectory match therefore differs from the one that most reliably selects the requested action.

\textbf{Dense interaction captions.} The effect of MAE reverses. Adding MAE lowers hand selection by 4.60 percentage points and target selection by 9.80 points. Both trajectory errors also increase. In the dense-caption setting, the native visual encoder alone performs better on all four metrics.

One possible explanation is that the second encoder provides information about grasp and contact that complements a coarse task description. Dense captions already describe many of these relations, leaving less ambiguity for the visual features to resolve. This could explain a smaller benefit from MAE. The comparison leaves the cause of the decline open, and only MAE was evaluated with dense captions.

The two ablations point to different roles for supervision and visual features. Under dense supervision, predicting discrete actions helps the continuous expert select the intended movement, whereas adding MAE provides no gain in our tests. Paidex therefore retains the native visual encoder, learns from both action objectives during pretraining, and generates continuous trajectories directly at deployment.

\subsection{Downstream Adaptation and Reinforcement Learning}

We next ask how efficiently the skills acquired during egocentric pretraining transfer to new tasks on a real robot. We compare Paidex and $\pi_{0.5}$~\cite{pi05} at two demonstration budgets, then examine which stages of each task improve when Paidex learns from its own rollouts. Finally, we test whether assigning credit to individual action segments improves on imitating successful trajectories.

\par\endgroup
\clearpage
\subsubsection{Data-Efficient Adaptation to Real-World Tasks}

The dual-arm Tianji robot has a Wuji Hand 2 on each arm, an overhead RGB camera, and a fisheye camera on each wrist. Success requires completing every stage shown for the task in Figure~\ref{fig:real-world-stages} from left to right.

\par\smallskip\noindent\begin{minipage}{\linewidth}
\centering
\includegraphics[width=.96\linewidth]{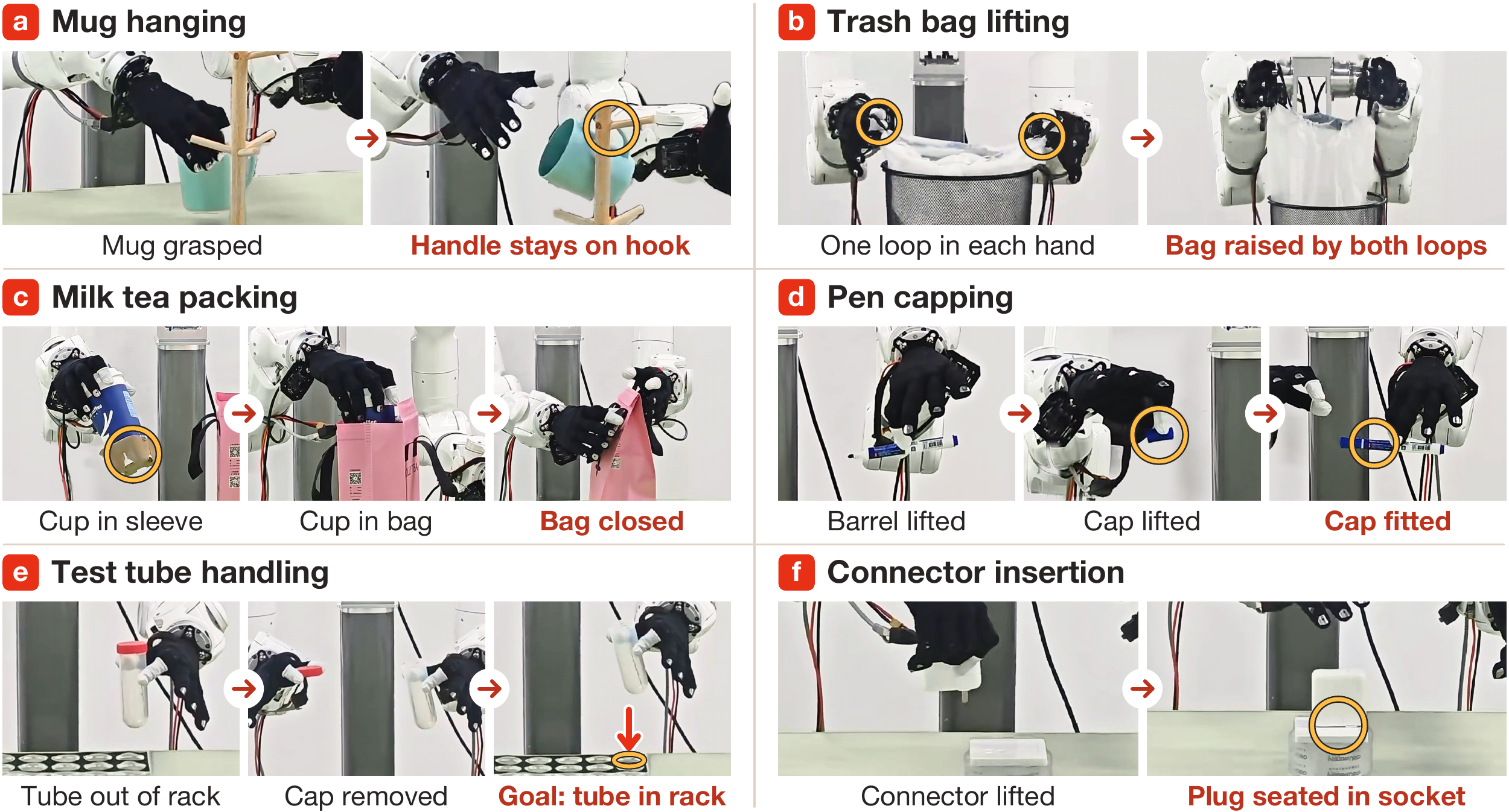}
\captionsetup{position=bottom,font=small,skip=5pt,hypcap=false}
\captionof{figure}{\textbf{Stage criteria for real-world manipulation.} Gold circles highlight contact points. Red labels mark the final stage. In (e), the downward arrow indicates the goal. The uncapped tube must stay in the rack after release.}\label{fig:real-world-stages}
\end{minipage}\par\smallskip

\textbf{Demonstration efficiency.} After supervised fine-tuning (SFT) on 10 demonstrations per task, Paidex achieves 28.3\% mean success across the six tasks, compared with 1.7\% for $\pi_{0.5}$ (Table~\ref{tab:paidex-demo-efficiency}). With 50 demonstrations per task, the two policies reach 53.3\% and 10.0\%, respectively, a gap of \textbf{43.3 percentage points}. Paidex also outperforms $\pi_{0.5}$ on every task when trained with \textbf{one fifth as many demonstrations} (10 versus 50 per task).

\textbf{From the first grasp to task completion.} With 50 demonstrations per task, Paidex completes the first stage in 78.3\% of trials and the full task in 53.3\%. In milk tea packing, it secures the cup in its sleeve in all ten trials, places it in the bag in six, and closes the bag in four.

\begin{table}[!htbp]
  \centering
  \captionsetup{position=top,skip=10pt}
  \caption{\textbf{Real-world adaptation with limited demonstrations.}
  Each entry gives full-task success (\%) over 10 trials, followed by stage rates in the order shown in Figure~\ref{fig:real-world-stages}. The mean weights all tasks equally.}
  \label{tab:paidex-demo-efficiency}
  \small
  \setlength{\tabcolsep}{6pt}
  \PaidexTableSpacing
  \begin{tabular}{lcccc}
    \toprule
    & \multicolumn{2}{c}{10 demonstrations}
    & \multicolumn{2}{c}{50 demonstrations} \\
    \cmidrule(lr){2-3}\cmidrule(lr){4-5}
    Task
    & \makebox[.131\linewidth]{$\pi_{0.5}$}
    & \makebox[.131\linewidth]{Paidex}
    & \makebox[.131\linewidth]{$\pi_{0.5}$}
    & \makebox[.131\linewidth]{Paidex} \\
    \midrule
    (a) Mug hanging
    & 0 (0, 0)     & 40 (50, 40)
    & 30 (40, 30)     & 80 (90, 80)       \\
    (b) Trash bag lifting
    & 0 (10, 0)       & 30 (50, 30)
    & 0 (10, 0)       & 50 (50, 50)       \\
    (c) Milk tea packing
    & 0 (0, 0, 0)    & 20 (90, 40, 20)
    & 0 (20, 0, 0)    & 40 (100, 60, 40)  \\
    (d) Pen capping
    & 0 (0, 0, 0)    & 10 (40, 10, 10)
    & 0 (20, 0, 0)    & 20 (50, 30, 20)   \\
    (e) Test tube handling
    & 0 (10, 0, 0) & 30 (60, 50, 30)
    & 10 (40, 20, 10) & 60 (80, 80, 60)   \\
    (f) Connector insertion
    & 10 (30, 10)     & 40 (70, 40)
    & 20 (40, 20)     & 70 (100, 70)      \\
    \midrule
    Mean task success
    & 1.7 & \textbf{28.3} & 10.0 & \textbf{53.3} \\
    \bottomrule
  \end{tabular}
\end{table}
\subsubsection{Improving Execution Reliability with Reinforcement Learning}

\textbf{Training protocol.} We start from the Paidex SFT policies trained with 50 demonstrations per task. We collect autonomous rollouts and 10--30 additional expert-corrected trajectories per task through DAgger~\cite{dagger}. In each round, we retain successful rollouts and score them offline with Yuheng~\cite{yuheng} to select and weight action segments by their contribution to task progress.

\textbf{Gains over SFT.} Yuheng-guided reinforcement learning raises mean task success from 53.3\% to 66.7\%, a gain of \textbf{13.3 percentage points} (Table~\ref{tab:paidex-real}). Trash bag lifting and milk tea packing each improve by 20 points, and the other four tasks each improve by 10. This comparison measures the combined benefit of additional robot experience and progress-guided updates.

\begin{table}[!htbp]
  \centering
  \captionsetup{position=top,skip=10pt}
  \caption{\textbf{Real-world performance before and after Yuheng-guided reinforcement learning.}
  $\pi_{0.5}$ and Paidex SFT use 50 demonstrations per task. We evaluate each policy in 10 trials per task.
  Each entry gives full-task success (\%) followed by stage success rates in parentheses.
  Gain is the improvement over Paidex SFT in percentage points (pp).
  We average over the six tasks before rounding.}
  \label{tab:paidex-real}
  \small
  \setlength{\tabcolsep}{6pt}
  \PaidexTableSpacing
  \begin{tabular}{lcccr}
    \toprule
    Task & $\pi_{0.5}$ & Paidex SFT & Paidex RL & Gain (pp) \\
    \midrule
    (a) Mug hanging          & 30 (40, 30)     & 80 (90, 80)      & \textbf{90} (90, 90)      & $+10$ \\
    (b) Trash bag lifting    & 0 (10, 0)       & 50 (50, 50)      & \textbf{70} (90, 70)      & $+20$ \\
    (c) Milk tea packing     & 0 (20, 0, 0)    & 40 (100, 60, 40) & \textbf{60} (100, 60, 60) & $+20$ \\
    (d) Pen capping          & 0 (20, 0, 0)    & 20 (50, 30, 20)  & \textbf{30} (80, 50, 30)  & $+10$ \\
    (e) Test tube handling   & 10 (40, 20, 10) & 60 (80, 80, 60)  & \textbf{70} (100, 90, 70) & $+10$ \\
    (f) Connector insertion  & 20 (40, 20)     & 70 (100, 70)     & \textbf{80} (100, 80)     & $+10$ \\
    \midrule
    Mean task success & 10.0            & 53.3 & \textbf{66.7} & $\mathbf{+13.3}$ \\
    \bottomrule
  \end{tabular}
\end{table}

\textbf{Which stages improve?} Success improves at 11 of 15 stages, including the final stage of every task and five of the nine intermediate stages. The other four rates are unchanged. The two 20-point gains come at different stages. In trash bag lifting, the robot grasps both loops in 90\% of trials after RL, up from 50\% after SFT. In milk tea packing, both policies secure the cup in its sleeve in every trial and place the cup in the bag in 60\% of trials. Only the final step improves, with bag closure rising from 40\% to 60\%.

A terminal reward tells us whether the robot completed the task, yet a successful rollout may contain both a missed grasp and the correction that enabled recovery. Does distinguishing these segments help beyond selecting successful rollouts?

\subsubsection{The Role of Segment-Level Credit Assignment}

We compare four policies on ten RoboTwin~2.0~\cite{robotwin} tasks, with 40 trials per task and policy. To isolate the effect of segment-level supervision, we train filtered behavior cloning (FBC) and our method on the same collected data with the same training budget. FBC imitates all actions in successful rollouts. Our method uses Yuheng to select and weight segments within those rollouts. We include the SFT policy and RECAP~\cite{recap} as baselines.

\begin{table}[!htbp]
  \centering
  \captionsetup{position=top,skip=10pt}
  \caption{\textbf{Post-training Paidex on RoboTwin~2.0.}
  Success rates (\%) over 40 trials per task and method.
  The mean weights all 10 tasks equally.
  Bold indicates the best result in each row, including ties.}
  \label{tab:robotwin-posttraining}
  \small
  \setlength{\tabcolsep}{6pt}
  \PaidexTableSpacing
  \begin{tabular}{lcccc}
    \toprule
    Task & SFT & FBC & RECAP & Yuheng (Ours) \\
    \midrule
    Microphone handover
    & 40.0 & 80.0 & 80.0 & \textbf{87.5} \\
    Block handover
    & \textbf{40.0} & 32.5 & 37.5 & 35.0 \\
    Two-can packing
    & \textbf{45.0} & 22.5 & 40.0 & \textbf{45.0} \\
    Block stacking
    & 30.0 & 27.5 & 25.0 & \textbf{37.5} \\
    Mug hanging
    & 7.5 & 5.0 & \textbf{12.5} & \textbf{12.5} \\
    Pot lifting
    & \textbf{40.0} & 32.5 & 30.0 & \textbf{40.0} \\
    Bowl stacking
    & 70.0 & \textbf{77.5} & \textbf{77.5} & 70.0 \\
    Object placement in a cabinet
    & 15.0 & 7.5 & 10.0 & \textbf{17.5} \\
    Phone placement on a stand
    & 25.0 & 32.5 & 27.5 & \textbf{47.5} \\
    Object placement on a stand
    & 32.5 & 42.5 & \textbf{47.5} & \textbf{47.5} \\
    \midrule
    Mean task success
    & 34.50 & 36.00 & 38.75 & \textbf{44.00} \\
    \bottomrule
  \end{tabular}
\end{table}

\textbf{Beyond trajectory filtering.} FBC raises mean success from 34.50\% after SFT to 36.00\%, while RECAP reaches 38.75\% (Table~\ref{tab:robotwin-posttraining}). Yuheng-guided training reaches 44.00\%, exceeding FBC by \textbf{8.00 percentage points} on average. It outperforms FBC on nine of ten tasks, with the largest gain on two-can packing (45.0\% versus 22.5\%). Bowl stacking is the only task on which FBC performs better.

\textbf{Fine-grained supervision across training stages.} The advantage over filtering whole trajectories echoes the motivation for Dense Interaction Captions. A task description alone leaves open how the hands coordinate at each step, just as a terminal reward leaves open which adjustment enabled success. During pretraining, the captions describe what each hand does in a short interaction. During post-training, Yuheng estimates how much that interaction advances the task. Both signals connect individual movements to their role in the task.

\subsection{Simulation Benchmarks}
\subsubsection{Multi-Stage Dexterous Manipulation on HandsOn}

Multi-stage dexterous manipulation requires a policy to coordinate
successive actions while maintaining the conditions necessary
for subsequent stages. Each interaction changes the physical
state of the environment and influences the feasibility of
future actions. We evaluate Paidex on HandsOn Core-50~\cite{handson} to
examine its ability to complete manipulation tasks across
diverse interaction demands.

\par\smallskip\noindent\begin{minipage}{\linewidth}
\captionsetup{position=top,skip=10pt,justification=justified,singlelinecheck=false,hypcap=false}
\captionof{table}{\textbf{HandsOn Core-50.}
Success denotes the task-macro success rate (\%) over 50 tasks.
Tasks $\geq$50\% counts tasks with at least 50\% success.
The last three columns give mean success rates by task category.
Baselines are from HandsOn~\cite{handson,handsboard} and TouchWAM~\cite{touchwam}. TouchWAM denotes the TouchWAM-preview entry.
DP trains one policy per task.
Gray denotes zero-shot agents (10 trials per task).
Best results among VLAs and WAMs are in bold.}\label{tab:paidex-handson}
\centering\small\setlength{\tabcolsep}{6pt}\PaidexTableSpacing
\begin{tabular}{llccccc}\toprule
Method & Type & Success & Tasks $\geq 50\%$ & Primitive & Functional & Contact-rich \\
& & & & (17) & (18) & (15) \\
\midrule
TouchWAM~\cite{touchwam} & WAM & 43.0 & 22 & 58.8 & 40.3 & 28.4 \\
FluxVLA-WAM v1.0~\cite{fluxwam} & WAM & 39.3 & 18 & 56.7 & 32.0 & 28.5 \\
GigaWorld-Policy-0.6~\cite{gigaworld} & WAM & 30.8 & 13 & 45.9 & 21.9 & 24.3 \\
OpenWAM~\cite{openwam} & WAM & 29.1 & 11 & 40.8 & 23.8 & 22.1 \\
FastWAM~\cite{fastwam} & WAM & 26.4 & 9 & 42.7 & 20.2 & 15.3 \\
$\pi_{0.5}$~\cite{pi05} & VLA & 24.9 & 10 & 40.4 & 14.6 & 19.7 \\
DM0.5~\cite{dm05} & VLA & 21.4 & 9 & 37.7 & 10.0 & 16.7 \\
LingBot-VLA~\cite{lingbot} & VLA & 19.7 & 8 & 26.9 & 14.3 & 17.9 \\
HY-Embodied~\cite{hyemb} & VLA & 18.9 & 8 & 27.1 & 13.3 & 16.4 \\
Motus~\cite{motus} & WAM & 18.1 & 5 & 30.1 & 11.5 & 12.3 \\
Spatial Forcing~\cite{spatial} & VLA & 12.4 & 3 & 17.9 & 8.5 & 10.9 \\
DP~\cite{dp} & IL, per task & 9.7 & 3 & 13.2 & 5.4 & 10.7 \\
\midrule
{\color{black!53}GPT-6.2 Astra} & {\color{black!53}Agent} & {\color{black!53}9.2} & {\color{black!53}3} & {\color{black!53}15.9} & {\color{black!53}5.6} & {\color{black!53}6.0} \\
{\color{black!53}Claude Fable 5.2} & {\color{black!53}Agent} & {\color{black!53}5.2} & {\color{black!53}1} & {\color{black!53}11.2} & {\color{black!53}1.1} & {\color{black!53}3.3} \\
{\color{black!53}GPT-6} & {\color{black!53}Agent} & {\color{black!53}5.2} & {\color{black!53}1} & {\color{black!53}7.6} & {\color{black!53}1.1} & {\color{black!53}7.3} \\
\midrule
\textbf{Paidex} & VLA & \textbf{50.3} & \textbf{25} & \textbf{72.0} & \textbf{41.1} & \textbf{36.7} \\
\bottomrule
\end{tabular}
\end{minipage}\par\smallskip

Among the methods in Table~\ref{tab:paidex-handson}, Paidex achieves the highest mean success rate on HandsOn Core-50 (50.3\%), 7.3 percentage points above TouchWAM. It is the only method in the table to reach at least 50\% success on half of the tasks. Paidex improves on TouchWAM in all three categories. The largest absolute gain is on primitive tasks (13.2 percentage points), while the largest relative gain is on contact-rich tasks (29\%, from 28.4\% to 36.7\%).

\subsubsection{Policy Sharing Across Hand Designs on DexJoCo-X}

We use DexJoCo-X~\cite{dexjoco} to test whether a single policy can control seven hands with different joint layouts and actuators. Each hand performs the same three single-arm and three bimanual tasks.

We train one Paidex policy on DexJoCo-X Training v1. All seven hands share a vision-language backbone and a continuous action expert. A hand identifier selects the input and output projections for each hand's native coordinates. The policy predicts absolute actuator targets and replans every 16 control steps. We evaluate the same checkpoint in three rounds of 50 trials for each of the 42 hand--task pairs, for 6,300 trials in total.

\par\smallskip\noindent\begin{minipage}{\linewidth}
\captionsetup{position=top,skip=10pt,justification=justified,singlelinecheck=false,hypcap=false}
\captionof{table}{\textbf{DexJoCo-X Training v1 success rates (\%).} Ego-Pi~\cite{egopi} trains one policy per hand. Being-H0.5~\cite{being} and Paidex train jointly across hands. We use the published Training v1 baseline results~\cite{dexjocov1}. Each overall mean covers 6,300 trials.}\label{tab:paidex-dexjoco}
\centering\small\setlength{\tabcolsep}{6pt}\PaidexTableSpacing
\begin{tabular}{lcccc}
\toprule
Method & Action representation & Single-arm & Bimanual & Mean \\
\midrule
$\pi_{0.5}$ + Ego-Pi & Native (absolute wrist) & 24.67 & 32.29 & 28.48 \\
Being-H0.5 & Native & 43.17 & 38.35 & 40.76 \\
Being-H0.5 & DexLatent & 33.52 & 27.08 & 30.30 \\
Being-H0.5 & FAAS & 41.90 & 41.33 & 41.62 \\
\midrule
\textbf{Paidex} & Native & \textbf{83.33} & \textbf{58.00} & \textbf{70.67} \\
\bottomrule
\end{tabular}
\end{minipage}\par\smallskip

\begin{samepage}
Paidex achieves 83.33\% success on single-arm tasks and 58.00\% on bimanual tasks (Table~\ref{tab:paidex-dexjoco}). The strongest baseline differs by setting. Being-H0.5 reaches 43.17\% with native actions on single-arm tasks and 41.33\% with FAAS on bimanual tasks. Overall, Paidex achieves 70.67\% success, 29.05 percentage points above Being-H0.5 with FAAS (41.62\%).\par\end{samepage}

\par\smallskip\noindent\begin{minipage}{\linewidth}
\captionsetup{position=top,skip=10pt,justification=justified,singlelinecheck=false,hypcap=false}
\captionof{table}{\textbf{DexJoCo-X Training v1 success rates (\%) by hand.} Each entry averages three tasks. For baselines, we average the published integer task rates~\cite{dexjocov1}. Table~\ref{tab:paidex-dexjoco} uses the original aggregate rates before task-level rounding. Bold marks the highest rate for each hand in each setting.}\label{tab:paidex-dexjoco-hands}
\centering\small\setlength{\tabcolsep}{6pt}\PaidexTableSpacing
\begin{tabular}{lccccccc}
\toprule
Method & Wuji & Allegro & Inspire & LEAP & \shortstack{LinkerHand\\L20} & \shortstack{Sharpa\\Wave} & XHand \\
\midrule
\multicolumn{8}{@{}l}{\textit{Single-arm}} \\
$\pi_{0.5}$ + Ego-Pi & 7.3 & 28.0 & 24.0 & 31.0 & 11.7 & 43.7 & 26.7 \\
Being-H0.5 (Native) & 37.3 & 17.7 & 68.7 & 49.0 & 50.7 & 40.7 & 39.0 \\
Being-H0.5 (DexLatent) & 15.3 & 14.3 & 71.3 & 42.3 & 35.7 & 20.0 & 35.7 \\
Being-H0.5 (FAAS) & 30.3 & 20.3 & 58.0 & 44.0 & 45.0 & 45.0 & 50.3 \\
\cmidrule{1-8}
\textbf{Paidex} & \textbf{81.3} & \textbf{74.0} & \textbf{80.0} & \textbf{83.3} & \textbf{90.7} & \textbf{92.7} & \textbf{81.3} \\
\midrule
\multicolumn{8}{@{}l}{\textit{Bimanual}} \\
$\pi_{0.5}$ + Ego-Pi & 29.3 & 11.7 & 44.7 & 24.3 & 46.0 & 38.7 & 31.3 \\
Being-H0.5 (Native) & 38.0 & 12.0 & 18.0 & 32.0 & 75.7 & 50.0 & 42.7 \\
Being-H0.5 (DexLatent) & 8.0 & 3.7 & 7.3 & 29.7 & 51.3 & 39.0 & 51.3 \\
Being-H0.5 (FAAS) & 38.0 & 21.0 & 13.0 & \textbf{38.7} & 77.3 & 51.3 & 50.0 \\
\cmidrule{1-8}
\textbf{Paidex} & \textbf{41.3} & \textbf{48.0} & \textbf{54.0} & 34.7 & \textbf{83.3} & \textbf{74.0} & \textbf{70.7} \\
\bottomrule
\end{tabular}
\end{minipage}\par\smallskip

Paidex leads on all seven hands in single-arm tasks and on six in bimanual tasks (Table~\ref{tab:paidex-dexjoco-hands}). The exception is LEAP on bimanual tasks, where Being-H0.5 with FAAS reaches 38.7\% and Paidex reaches 34.7\%. Paidex's success rates range from 74.0\% to 92.7\% on single-arm tasks and from 34.7\% to 83.3\% on bimanual tasks. The wider range suggests that coordinating two hands remains a challenge for a shared policy.

\subsubsection{Robustness Across Scenes and Embodiments on Bench2Dex}

We evaluate a single Paidex-4B checkpoint on Bench2Dex~\cite{bench2dex} across 26 bimanual tasks and 12 arm--hand combinations. Each task uses a fixed embodiment and 50 trials per condition. Relative to the reference scene (None), Equi.\ varies object poses and table height, while Inv.\ changes appearance, lighting, distractors and camera pose. Full combines both sets of perturbations.

\par\smallskip\noindent\begin{minipage}{\linewidth}
\captionsetup{position=top,skip=10pt,justification=justified,singlelinecheck=false,hypcap=false}
\captionof{table}{\textbf{Bench2Dex results.} We report selected leaderboard baselines~\cite{benchboard}. Both GR00T variants omit tactile input. SR and LSCR denote mean success and stage completion rates (\%) across four conditions. GPT-6 Astra reports Full only (3 trials per task, $10\times$ execution budget, in-context learning). Bold marks the best values shown.}\label{tab:paidex-bench2dex}
\centering\small\setlength{\tabcolsep}{6pt}\PaidexTableSpacing
\begin{tabular}{lcccccccc}
\toprule
Policy & None & Equi. & Inv. & Full & SR & LSCR & Eff. & Score \\
\midrule
DexMan~\cite{dexman} & 55.46 & 54.15 & 59.54 & 56.38 & 56.38 & 75.26 & 0.9482 & 68.72 \\
VITRA2-preview~\cite{vitra} & 56.62 & 52.92 & 58.92 & 59.38 & 56.96 & 74.84 & 0.9372 & 68.68 \\
HWM-0~\cite{hwm} & 56.46 & \textbf{59.85} & 57.92 & 55.54 & 57.44 & 69.12 & \textbf{1.0207} & 67.16 \\
WorldScape Policy 2.5-Preview~\cite{worldscape} & 63.00 & 46.85 & 48.00 & 49.46 & 51.83 & 73.96 & 0.9782 & 66.39 \\
GigaWorld-Policy-0.6~\cite{gigaworld} & 55.38 & 48.23 & 51.38 & 50.46 & 51.37 & 70.91 & 0.9618 & 64.64 \\
Phoenix-MWA~\cite{phoenix} & 54.15 & 38.54 & 44.08 & 45.62 & 45.60 & 65.61 & 0.9025 & 59.07 \\
GR00T N1.7~\cite{groot17} & 39.38 & 13.15 & 28.46 & 27.92 & 27.23 & 45.50 & 0.9404 & 42.13 \\
$\pi_{0.5}$~\cite{pi05} & 35.20 & 21.20 & 26.80 & 26.20 & 27.40 & 44.70 & 0.9600 & 42.05 \\
GR00T N1.5~\cite{groot15} & 38.00 & 16.30 & 24.30 & 20.80 & 24.90 & 45.20 & 0.9300 & 40.84 \\
GPT-6 Astra ($10\times$ + ICL)~\cite{astra} & --- & --- & --- & 61.54 & --- & --- & --- & --- \\
\midrule
\textbf{Paidex} & \textbf{64.23} & 57.69 & \textbf{63.54} & \textbf{61.62} & \textbf{61.77} & \textbf{77.66} & 0.9572 & \textbf{72.32} \\
\bottomrule
\end{tabular}
\end{minipage}\par\smallskip

Paidex achieves a mean success rate of 61.77\% across the four conditions, 4.33 percentage points above HWM-0 (Table~\ref{tab:paidex-bench2dex}). Changes in appearance, illumination, distractors, and camera pose have little effect on performance, with success decreasing from 64.23\% to 63.54\%. Even when these visual changes are combined with variations in object poses and table height, Paidex retains a success rate of 61.62\%. These perturbations jointly affect how objects appear and where the robot must establish contact. Maintaining performance under both types of variation suggests that Paidex can adapt its actions to the spatial configuration of the scene while remaining robust to changes in visual context.

\par\smallskip\noindent\begin{minipage}{\linewidth}
\captionsetup{position=top,skip=10pt,justification=justified,singlelinecheck=false,hypcap=false}
\captionof{table}{\textbf{Bench2Dex success rates (\%) by arm and hand.} We average success rates across tasks for each arm--hand combination. Selected baselines follow the leaderboard~\cite{benchboard}. GPT-6 Astra uses the Full-only protocol in Table~\ref{tab:paidex-bench2dex}. All other rows average four conditions with 50 trials per task per condition. Bold marks the highest four-condition mean in each column.}\label{tab:paidex-bench2dex-by-embodiment}
\centering
\small
\setlength{\tabcolsep}{1pt}
\PaidexTableSpacing
\newcommand{\PaidexArmHeader}[1]{{\small #1}}
\newcommand{\PaidexHandHeader}[1]{{\footnotesize #1}}
\begin{tabular}{@{}l*{12}{c}@{}}
\toprule
 & \multicolumn{5}{c}{\PaidexArmHeader{UR5}}
 & \multicolumn{2}{c}{\PaidexArmHeader{xArm7}}
 & \multicolumn{2}{c}{\PaidexArmHeader{Panda}}
 & \PaidexArmHeader{RM65} & \PaidexArmHeader{IIWA7} & \PaidexArmHeader{JAKA ZU7} \\
\cmidrule(l{2pt}r{2pt}){2-6}\cmidrule(l{2pt}r{2pt}){7-8}\cmidrule(l{2pt}r{2pt}){9-10}%
\cmidrule(l{2pt}r{2pt}){11-11}\cmidrule(l{2pt}r{2pt}){12-12}\cmidrule(l{2pt}){13-13}
Model & \PaidexHandHeader{Schunk} & \PaidexHandHeader{RH56DFX} & \PaidexHandHeader{RH5DG2}
 & \PaidexHandHeader{Wuji} & \PaidexHandHeader{Shadow} & \PaidexHandHeader{LEAP}
 & \PaidexHandHeader{Ability} & \PaidexHandHeader{Allegro} & \PaidexHandHeader{Orca}
 & \PaidexHandHeader{Revo2} & \PaidexHandHeader{Sharpa} & \PaidexHandHeader{DexHand021} \\
\midrule

DexMan & 75.25 & 77.17 & 64.00 & \textbf{86.00} & 18.75 & 82.50 & 21.50 & 48.50 & \textbf{71.25} & 25.00 & 23.50 & 80.50 \\
VITRA2-preview & 89.75 & 77.83 & 76.50 & 49.75 & 28.75 & \textbf{83.67} & 52.75 & 0.00 & 33.75 & 45.00 & \textbf{28.00} & 83.50 \\
HWM-0 & 93.75 & 80.50 & \textbf{85.83} & 77.50 & \textbf{57.50} & 77.67 & \textbf{63.25} & 0.00 & 44.25 & 0.00 & 0.83 & \textbf{86.50} \\
\textls[-42]{WorldScape 2.5-Preview} & 90.00 & 65.00 & 63.67 & 47.75 & 16.00 & 67.33 & 42.25 & 23.50 & 62.50 & 40.00 & 26.33 & 60.00 \\
GigaWorld-Policy-0.6 & 92.75 & 67.67 & 73.33 & 68.75 & 14.50 & 62.67 & 33.75 & 30.00 & 35.00 & 50.50 & 21.17 & 40.50 \\
Phoenix-MWA & 75.25 & 56.17 & 74.17 & 29.50 & 16.50 & 70.50 & 22.00 & 23.00 & 59.00 & 30.00 & 14.50 & 52.00 \\
GR00T N1.7 & 46.25 & 38.50 & 25.83 & 21.75 & 3.25 & 43.67 & 23.75 & 13.00 & 43.50 & 11.25 & 12.17 & 35.00 \\
$\pi_{0.5}$ & 42.50 & 37.83 & 25.83 & 14.75 & 3.00 & 50.50 & 21.25 & 21.50 & 46.75 & 7.75 & 13.50 & 35.00 \\
GR00T N1.5 & 61.75 & 26.50 & 19.83 & 11.75 & 1.25 & 43.17 & 26.25 & 8.00 & 40.25 & 8.25 & 9.17 & 43.50 \\
\textls[-42]{GPT-6 Astra (Full only)} & 50.00 & 77.78 & 55.56 & 83.33 & 33.33 & 55.56 & 50.00 & 100.00 & 100.00 & 83.33 & 44.44 & 0.00 \\
\midrule
\textbf{Paidex} & \textbf{95.50} & \textbf{83.00} & 80.17 & 60.25 & 27.25 & 78.00 & 43.00 & \textbf{68.50} & 56.00 & \textbf{63.25} & 25.17 & 48.00 \\
\bottomrule
\end{tabular}
\end{minipage}\par\smallskip

With a single jointly trained checkpoint, Paidex achieves the highest four-condition mean among the methods in Table~\ref{tab:paidex-bench2dex-by-embodiment} for four of the twelve arm--hand combinations. These are UR5 with Schunk or RH56DFX, Panda with Allegro, and RM65 with Revo2. Performance varies considerably even on the same arm. For example, on UR5, Paidex reaches 95.50\% with Schunk and 27.25\% with Shadow. Each combination is evaluated on a different set of tasks, so the differences reflect both task difficulty and embodiment.

\begingroup
\setlength{\parskip}{5pt plus 1pt minus 1pt}
\normalsize
\section{Related Work}

\subsection{Scaling Data and Model Capacity for Manipulation}

Large-scale pretraining has become central to building generalist robot policies. As datasets and models have grown, robot policies have improved at learning multiple tasks, generalizing across scenes, and adapting to new tasks~\cite{rt1,rtx,octo,openvla,pi0}.

Large robot datasets broaden the range of tasks, environments, and embodiments available for pretraining~\cite{rtx,droid,agibot}. Collecting demonstrations by teleoperating physical robots, however, requires substantial hardware and human effort. To collect demonstrations at scale, researchers have turned to handheld manipulation devices~\cite{umi,xiaomi} and egocentric recordings of people performing everyday tasks~\cite{egodex,egoverse,egoscale}.

Recent studies examine how policy performance scales with data volume, data diversity, and model capacity~\cite{xiaomi,lin,hpt,scalevla,egoscale}. EgoScale~\cite{egoscale} reports a log-linear relationship between the amount of egocentric human data and validation loss. Xiaomi-Robotics-1~\cite{xiaomi} shows that increasing either dataset size or model capacity improves action prediction during pretraining and that these gains carry over to real robots after post-training.

How the granularity of language supervision shapes these scaling trends in egocentric pretraining remains less well understood. Using 200,000 hours of egocentric human demonstrations, we study the interplay between data volume, model capacity, and language supervision. We also investigate whether the resulting skills transfer across robot embodiments and reduce the number of demonstrations needed to learn new tasks.

\begin{samepage}
\subsection{Language Annotation for Manipulation}

Natural language gives multitask policies a common way to specify goals across objects, scenes, and tasks~\cite{rt1,octo,openvla,pi0,lynch}. As tasks grow longer and more complex, a single instruction can leave changes in local goals, object states, and the roles of the two hands implicit. When the scene alone predicts what a demonstrator will do next, policies can learn visual shortcuts that make them less responsive to language~\cite{liberocf,langgap}.\par
\end{samepage}

Advances in vision--language models have made it possible to enrich the language supervision in existing demonstrations through automatic annotation and relabeling~\cite{dial,flora,demian}. Recent approaches introduce semantic subtask labels and instructions at multiple levels of detail~\cite{pi05,egosteer}, capture changes in scene state, and annotate individual actions and object interactions~\cite{xiaomi,demian,touchwam}. Xiaomi-Robotics-1~\cite{xiaomi} describes how grippers and objects change state over fixed-length clips. TouchWAM~\cite{touchwam} segments demonstrations into subtasks and captions each one using a common procedure across heterogeneous datasets.

In dexterous manipulation, people can achieve the same goal with different hand movements, contact patterns, and divisions of labor between the hands. As datasets grow more diverse, a single task description can correspond to an increasingly broad distribution of actions. To generate \emph{dense interaction captions}, we start a new segment whenever the action, target object, or contact state changes. Each caption describes the initial scene and each hand's motion, target, and final state. By aligning language with motion at this granularity, we aim to help the policy distinguish different intentions in similar scenes and recognize the same interaction across diverse settings.

\subsection{Transferring Egocentric Human Demonstrations to Robots}
Egocentric recordings capture a wide range of everyday skills, hand--object interactions, and patterns of bimanual coordination~\cite{egodex,egoverse,egoscale}. Differences in kinematics, degrees of freedom, visual observations, and action spaces complicate direct transfer from human demonstrations to robots~\cite{dexcap,unidex,egoscale}.

One line of work uses hand pose estimation, motion retargeting, and contact-aware optimization to convert human motion into action targets for robot hands~\cite{dexcap,unidex,egocpt}. Another aligns motion across coordinate frames and maps joints with similar functions to shared action dimensions, allowing policies to learn from different embodiments~\cite{touchwam,unidex,being,aceego,ironmind}.
Training strategies range from jointly training on human and robot demonstrations~\cite{aceego,ironmind,dexwild} to pretraining on large human datasets and then adapting the policy with robot data~\cite{egoscale,egosteer}. These studies show that human demonstrations can provide manipulation priors that improve generalization and reduce the need for robot demonstrations on downstream tasks.

Humans and robots often share manipulation goals, ways of interacting with objects, and patterns of bimanual coordination despite their different kinematics. We hypothesize that language can provide a common semantic representation of these shared skills. We use dense interaction captions to link human hand trajectories to fine-grained descriptions of what each hand does. We then study how the resulting priors transfer across robot embodiments and support adaptation to new tasks with limited robot demonstrations.

\par\endgroup

\section{Conclusion}
We introduced Paidex, a vision-language-action model for dexterous manipulation pretrained on approximately 200,000 hours of egocentric human demonstrations. A central challenge in learning from these demonstrations is that the task description stays the same as the demonstrator switches hands, changes targets, and makes or breaks contact. Dense Interaction Captions describe how each hand interacts with its target as the task unfolds. We align the captions with short motion sequences and jointly train Paidex to predict discrete action tokens and generate continuous trajectories.

On EgoDex, increasing the amount of pretraining data or the model size improved paired instruction following even as best-of-$K$ trajectory error leveled off. Holding the scene fixed and changing only the requested hand or target revealed gains in action selection that trajectory error alone obscured. At a fixed data volume, the policy trained with dense captions followed instructions more reliably than the policy trained with task descriptions alone. This advantage persisted even when both policies received only short task descriptions at inference.

Across three simulation benchmarks, Paidex controlled a range of robotic hands, including seven hand designs with a single policy on DexJoCo-X. On all six real-world tasks, Paidex outperformed $\pi_{0.5}$ with one fifth as many demonstrations per task. With 50 demonstrations per task, mean success rose from 53.3\% after supervised fine-tuning to 66.7\% after Yuheng-guided reinforcement learning with additional robot rollouts and expert corrections. Together, these results highlight the value of supervising individual interactions within a task. Dense captions distinguish actions that serve the same goal, while progress scores identify which segments of a rollout advance that goal.

\clearpage
\begingroup
\renewcommand{\bibfont}{\fontsize{9.25}{11.3}\selectfont}
\setlength{\bibsep}{4.6pt plus 0.4pt minus 0.25pt}
\renewcommand{\bibsection}{\section*{\refname}\markboth{\refname}{\refname}}
\phantomsection
\addcontentsline{toc}{section}{\refname}
\bibliographystyle{unsrt}
\bibliography{references}
\endgroup
\end{document}